\PassOptionsToPackage{table,dvipsnames}{xcolor}
\documentclass[]{style}

\usepackage{marvosym}

\title{HierGeo: Place-Aware Image-Text Retrieval\\for Earth Observation}

\author[1]{{Shubham Patle}}
\author[1]{{Muhammad Zaigham Zaheer}}
\author[1]{{Salman Khan}}
\affiliation[1]{Mohamed bin Zayed University of Artificial Intelligence}

\usepackage{amsmath}
\usepackage{amssymb}
\usepackage{graphicx}
\usepackage{booktabs}
\usepackage{hyperref}
\usepackage{cleveref}
\crefname{section}{Sec.}{Secs.}
\Crefname{section}{Sec.}{Secs.}
\crefname{appendix}{App.}{Apps.}
\crefname{table}{Tab.}{Tabs.}
\crefname{figure}{Fig.}{Figs.}
\setcitestyle{numbers,square,sort&compress,citesep={,}}
\usepackage{enumitem}
\usepackage{multirow}
\usepackage{microtype}
\usepackage{tabularx}
\usepackage{makecell}

\hypersetup{
  colorlinks=true,
  linkcolor=metablue,
  citecolor=metablue,
  urlcolor=metablue,
}

\abstract{
Earth observation (EO) vision-language models have grown in popularity, yet two limitations remain. First, existing EO training data relies on short category labels or generic captions that describe a typical scene of a category and rarely state where an image was taken. This limits performance on queries beyond coarse scene categories. Second, existing EO vision-language models rank images by overall image-text similarity, which often overlooks the place named in a query. They struggle with queries that combine semantic intent with place constraints, such as a named country or city. To address these limitations, we propose \textbf{HierGeo}, a hierarchical retrieval framework that pairs geographically grounded data with a pipeline that resolves place constraints before semantic ranking. We also introduce \textbf{HierGeo-Train}, which combines public satellite imagery with crowdsourced points of interest across 140 countries and 2,460 country-city pairs. It contains 464,553 image-caption pairs whose captions state a category, visible attributes, city, and country. We also introduce \textbf{HierGeo-Bench}, a benchmark of 23,470 place-constrained text-to-image queries over a known collection with metadata-defined relevance. Fine-tuning with HierGeo-Train improves zero-shot classification and cross-modal retrieval for both CLIP and SigLIP2. Our best model, SigLIP2-(Ours), raises mean zero-shot classification accuracy on seven EO benchmarks by 3.49 percentage points over the pretrained SigLIP2. On HierGeo-Bench, first filtering the gallery to the place named in the query and then ranking by image-text similarity is far more accurate than ranking the whole gallery with the place written in the query text (0.59-0.66 against at most 0.184 nDCG@10 on held-out scenes). When images carry no place labels, a learned router that predicts the place from the image embeddings recovers 70-80\% of the gain of country filtering.\par\vspace{6pt}
}

\newcommand{\hficon}{\raisebox{-0.15em}{\includegraphics[height=1.15em]{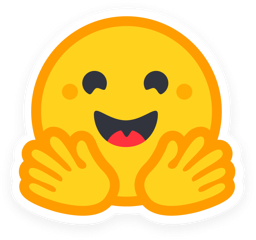}}}
\newcommand{\projecticon}{\raisebox{-0.1em}{\Large\Mundus}}
\resource{\projecticon}{Project Page}{https://mbzuai-oryx.github.io/HierGeo/}

\resource{\hficon}{Data}{https://huggingface.co/datasets/shubhampatle/HierGeo-Data}

\definecolor{GainColor}{HTML}{1B7F3B}
\definecolor{BadColor}{HTML}{B3261E}
\definecolor{rowhl}{HTML}{FFFBE6}
\definecolor{hgblue}{HTML}{0064E0}
\definecolor{hgorange}{HTML}{E07B00}
\definecolor{hggreen}{HTML}{1B7F3B}
\definecolor{hggray}{HTML}{5F6B73}

\usepackage[utf8]{inputenc}
\usepackage[T1]{fontenc}
\usepackage{url}
\usepackage{amsfonts}
\usepackage{nicefrac}
\usepackage{float}
\usepackage{xspace}
\usepackage{colortbl}
\usepackage{tikz}
\usetikzlibrary{arrows.meta,positioning,fit,calc,shapes.geometric,shapes.symbols,backgrounds,shadows}
\usepackage{fontawesome5}
\usepackage[export]{adjustbox}

\newcommand{\ours}{HierGeo\xspace}
\newcommand{\oursdata}{HierGeo-Train\xspace}
\newcommand{\oursbench}{HierGeo-Bench\xspace}

\newcommand{\eg}{\textit{e.g.}}

\newcommand{\up}[1]{{\scriptsize\textcolor{GainColor}{$+$#1}}}
\newcommand{\dn}[1]{{\scriptsize\textcolor{BadColor}{$-$#1}}}

\newcommand{\hl}{\rowcolor{rowhl}}

\newtcolorbox{promptbox}[1]{
  enhanced, breakable,
  colback=metabg!65!white, colframe=metablue!72!black,
  colbacktitle=metablue!14!white, coltitle=metafg,
  fonttitle=\small\sffamily\bfseries, fontupper=\footnotesize\ttfamily\raggedright,
  title={#1}, boxrule=0.5pt, arc=3pt,
  left=5pt, right=5pt, top=4pt, bottom=4pt, before skip=5pt, after skip=6pt,
}
\begin{document}

\maketitle

\vspace{-0.5em}
\input{arxiv/figures/fig_teaser}

\setlength{\abovedisplayskip}{6pt}
\setlength{\belowdisplayskip}{6pt}

\section{Introduction}
\label{sec:intro}

Earth observation (EO) imagery is widely used for environmental monitoring, infrastructure assessment, land-use analysis, and climate change mitigation. As the volume and diversity of EO data continue to grow, there is an increasing need for models that can capture a broad range of visual concepts in satellite imagery. Vision-language models such as CLIP~\cite{radford2021learningtransferablevisualmodels} and ALIGN~\cite{jia2021scaling} have demonstrated that representations learned from large-scale image-text pairs can transfer effectively across a range of visual tasks. Building on this approach, several domain-specific models have been developed for EO, including RemoteCLIP~\cite{liu2024remoteclip}, SkyCLIP~\cite{wang2024skyscript}, and GeoRSCLIP~\cite{zhang2024rs5m}. These models have shown strong performance on standard zero-shot classification and cross-modal retrieval benchmarks. Despite this progress, existing benchmarks do not address a common practical scenario: an analyst searching for satellite imagery of a particular category within a specific country or city. Supporting such place-constrained queries requires not only training data that records the geographic location of each image, but also a retrieval procedure that accounts for the place specified in the query.

Existing training data, however, does not fully meet the first requirement. Most EO vision-language datasets follow one of two approaches. The first relies on fixed rules to produce short captions from existing annotations or map tags, often containing little more than a class name~\cite{liu2024remoteclip, wang2024skyscript}. The second uses language models to generate longer captions~\cite{zhang2024rs5m, ge2025rsteller, yuan2024chatearthnet}. Although these captions provide more detail, they are often generic, describing what is typically associated with a category rather than the content of a particular image. They also rarely specify where the image was taken. Consequently, models trained on such data learn broad semantic associations but receive limited supervision for the visual cues that distinguish specific infrastructure or for regional variations within the same land-cover type.
We introduce \oursdata{}, a geographically grounded EO vision-language dataset that combines publicly available satellite imagery~\cite{gajeshladhar_corefive_2025} with crowdsourced global points of interest (POIs)~\cite{foursquare2024osplaces}. The dataset contains 464,553 image-caption pairs covering 140 countries and 2,460 country-city pairs. Each caption describes the scene category and its visible attributes, along with the city and country in which the image was taken. Unlike the visual descriptions, which are generated from the image and POI information, the place names are taken directly from the image metadata.

The second requirement concerns the retrieval procedure itself, since grounded captions alone do not make retrieval place-aware. Existing EO models embed the query and every image into a shared space and rank the images by overall similarity. This matching captures what a scene looks like, but it often overlooks the place named in the query. Ranking by overall similarity alone thus falls short on queries such as ``find industrial zones in Brazil'' or ``show me airports with red rooftops in Turkey''. When the whole corpus is searched with the category text alone, the top results come from the wrong countries (\cref{fig:teaser}). Writing the place into the query text does not close this gap. On held-out scenes, which have no patch in the training split, ranking with the place in the query text reaches at most 0.184 nDCG@10, the normalised discounted cumulative gain over the top ten results. Filtering on the stored country and city gives 0.59-0.66 (\cref{tab:router}).
We therefore propose \ours{}, a retrieval framework that combines geographically grounded training data with a hierarchical pipeline that resolves place constraints before semantic ranking (\cref{sec:method}). A deterministic parser resolves the place named in the query, and a metadata filter keeps only the image patches whose stored place labels match it. We call this parser-plus-filter step routing. A vision-language model then ranks the remaining patches by visual content. For patches without place labels, a learned router predicts the place of each patch from its stored image embedding. Standard EO retrieval benchmarks do not test place-constrained retrieval. To test it, we introduce \oursbench{} (\cref{ssec:exp_geo}), a benchmark of natural-language queries that combine scene categories with country- and city-level place constraints, with relevance defined by metadata over a known collection.

Our experiments support both parts of this design. On the data side, fine-tuning on the training split of \oursdata{} (\cref{ssec:exp_impl}) improves the mean zero-shot classification accuracy and the mean recall in cross-modal retrieval of both backbones, CLIP and SigLIP2 (\cref{sec:experiments}). Our best model, SigLIP2-(Ours), raises mean zero-shot classification accuracy on seven EO benchmarks by 3.49 percentage points (pp) and mean recall on the RSICD and RSITMD retrieval benchmarks by 2.43\,pp over the pretrained SigLIP2~\cite{tschannen2025siglip}. A model fine-tuned on captions with place names also learns where an image was taken. On held-out scenes, SigLIP2-(Ours) names the correct country for 53.4\% of the patches, compared with 23.9\% for the pretrained SigLIP2 (\cref{app:geoprobe}). On identical images, SigLIP2 fine-tuned on full captions reaches a country top-1 accuracy $5.3$\,pp higher than with the place names removed (\cref{app:ablation}).

On the retrieval side, filtering on the stored country label gives a gain over ranking the whole gallery with the category text, and the learned router recovers 70-80\% of this gain on held-out scenes (\cref{ssec:exp_geo}). Under the country+city filter on the full \oursbench{} corpus, the vision-language rankers reach 0.45-0.51 nDCG@10. A metadata-only lexical ranker, which matches the query category against the stored POI and category fields without using the image, obtains 0.626, as expected when relevance is defined from the same fields. Geo-aware EO benchmarks should report this baseline as a reference (\cref{ssec:exp_geo}).

Our main contributions are as follows:
\begin{itemize}
\item We introduce \oursdata{}, a POI-grounded EO dataset of 464,553 image-caption pairs across 140 countries. Every caption names the city and country of its patch.

\item We show that fine-tuning on \oursdata{} improves the mean zero-shot classification accuracy and the mean recall in cross-modal retrieval of both CLIP and SigLIP2 on standard EO benchmarks, using a single checkpoint per model for both tasks. We also show that captions with place names teach SigLIP2 to recognise the country of held-out scenes.

\item We propose the \ours{} retrieval pipeline, which resolves place constraints before semantic ranking. A learned router extends it to patches without place labels. We also introduce \oursbench{} for place-constrained retrieval, with a metadata-only lexical ranker as its reference.
\end{itemize}

\section{Related Work}
\label{sec:related}

\paragraph{EO vision-language data.} Most progress in vision-language modelling for EO has come from building large-scale image-text datasets. RemoteCLIP~\cite{liu2024remoteclip} converts detection and segmentation annotations into captions. SkyScript~\cite{wang2024skyscript} links satellite tiles with OpenStreetMap metadata, and RS5M/GeoRSCLIP~\cite{zhang2024rs5m} scales pretraining using filtered web data and generated captions. More recent EO CLIP models include DOFA-CLIP~\cite{xiong2025dofa} and FarSLIP~\cite{li2025farslip}. Other works extend EO vision-language learning towards captioning, visual dialogue, grounding, and open-vocabulary interpretation, including RS-CapRet~\cite{silva2024large}, GeoChat~\cite{kuckreja2024geochat}, SkySense-O~\cite{zhu2025skysense}, SegEarth-OV~\cite{li2025annotation}, and VRSBench~\cite{li2024vrsbench}. A recent survey organises this line of work into contrastive, conversational, and generative geo-foundation models~\cite{zhou2026towards}.

Closest to our data are datasets that enrich satellite captions with geographic information. UrbanCross~\cite{zhong2024urbancross} uses geo-tags from three countries and treats countries as domains to adapt across. LuoJiaHOG~\cite{zhao2025luojiahog} builds a geo-aware caption dataset through hierarchical spatial sampling and a land-use label hierarchy. OSMDA~\cite{ailuro2026osmda} generates captions from rendered OpenStreetMap tiles. GeoMeld~\cite{hasan2026geomeld} builds about 2.5M spatially aligned multi-sensor samples for multimodal pretraining, with captions that are synthesised and verified from spectral signals, terrain statistics, and structured geographic metadata. However, none of these datasets writes the city and country into every caption or tests retrieval under a place constraint. \oursdata{} and \oursbench{} add these two elements. \oursdata{} takes its place names and categories from crowdsourced POIs and adds generated attribute phrases. Each image-caption pair thus records the category, the visible attributes, and the place of a patch.

\paragraph{Location-aware representation learning.} A second line of work builds location into the learned representation. GeoCLIP~\cite{vivanco2023geoclip} aligns image embeddings with GPS coordinates for geo-localisation, and SatCLIP~\cite{klemmer2025satclip} learns general-purpose location embeddings from globally distributed Sentinel-2 tiles. GRAFT~\cite{mall2024remote} transfers semantics from co-located ground-level imagery, and SatMIP~\cite{bourcier2024learning} uses satellite acquisition metadata as textual supervision. GeoPriorCLIP~\cite{liang2026geopriorclip} injects map-derived geographic priors into an EO CLIP model and evaluates it on cross-modal retrieval. CSP~\cite{mai2023csp} and FLAVARS~\cite{corley2025flavars} likewise add location through a contrastive objective between images and encoded coordinates. Sat2Cap~\cite{dhakal2024sat2cap} predicts the semantics of co-located ground-level images conditioned on location and time. These methods target geo-localisation, geo-prediction, zero-shot transfer, or unconstrained retrieval, and do not address cross-modal retrieval under explicit, user-defined place constraints. They also place geographic knowledge inside the representation, whereas \ours{} treats the place as a controllable constraint that is resolved from the query and applied through stored metadata at inference time. The two approaches are therefore complementary.

\paragraph{Constrained cross-modal retrieval.} Cross-modal retrieval in remote sensing has traditionally used flat ranking, in which text and image embeddings are compared by cosine similarity~\cite{yuan2022exploring}. This matching depends on how well visual features align with semantic descriptions, which semantic-guided visual encoders aim to improve~\cite{chen2024progressive}. Flat ranking is effective for semantic matching, but it does not incorporate structured constraints such as country or region. CLOSP~\cite{cambrin2025closp} adds coordinates to text-to-image retrieval over Sentinel imagery, but it does not address place names in the query. \ours{} builds on filtered vector search, in which a structured predicate restricts the candidates before or during nearest-neighbour ranking~\cite{gollapudi2023filtered, patel2024acorn}. We bring this technique to place-constrained EO retrieval. Our contribution lies in the grounded data, the benchmark, a learned router for patches without place labels, and a measurement of how much the vision-language model contributes once the place is resolved.

\section{Method}
\label{sec:method}

\subsection{Overview of the Architecture}
\label{ssec:arch}

\input{arxiv/figures/fig_architecture}

\ours{} performs place-constrained retrieval from natural-language queries. It first resolves the place named in the query and then ranks, by visual content, only the patches of that place. As shown in \cref{fig:Architecture}, it consists of four components: intent decoding, location resolution, a geo-indexed vector database, and a vision-language model. The database stores the image embeddings of the \oursdata{} patches (\cref{sec:dataset}), and we refer to it below as the index.

\subsection{Intent Decoding}
\label{ssec:intent}

Intent decoding separates a query $q$ into two parts: the place $loc$ and the physical properties $prop$, which are the category and any visible attributes. Different words or abbreviations may refer to the same place. For example, ``USA'', ``US'', and ``United States'' are all mapped to $loc = \text{United States}$. We implement intent decoding as a deterministic parser. The parser first finds the longest country name or unambiguous alias in the query. It then looks for a city of that country at the end of the place phrase. Details and probe-query tests are given in \cref{app:routing}, and a comparison with a learned resolver on free-form place names in \cref{app:freeform}.

\subsection{Location Resolution}
\label{ssec:country}

Location resolution maps the place $loc$ to a part of the index. We use the country as the base unit of place, because countries are easy to name in natural language, and we refine the place to a city when the query names one. A named city selects the corresponding shard among the 2,460 country-city pairs of \oursdata{}, where a shard is the subset of the index that holds the patches of one place. If no country is named, or the named country is not among the 140 corpus countries, \ours{} applies no filter and falls back to global search over the whole corpus.

We also test a learned country resolver, a linear classification head on the text encoder of the vision-language model. We compare it with the deterministic parser on our benchmark \oursbench{} (\cref{ssec:exp_geo}). For all 4,454 queries with positives (queries with at least one relevant patch), the learned country resolver gives the same routes and the same top-10 rankings as the parser. The two differ only on queries without positives. There, the learned country resolver sometimes sends a query that names an absent country to an unrelated shard instead of falling back to global search. We therefore use the deterministic parser throughout.

\subsection{Geo-Indexed Vector Database and Search}
\label{ssec:vectordb}

For efficiency, we build the geo-indexed vector database in advance (the ``vector DB'' of \cref{fig:Architecture}). It maps each country, and each city within it, to the corresponding set of patch embeddings. At query time, a metadata filter keeps as candidates only the patches of the resolved country (or city). For the \oursbench{} queries with positives, this filter reduces the median candidate set from 464,553 patches to 284. The candidate embeddings are then ranked against the text embedding of $prop$. Country and city are the first two levels of the filter. A third level can be added when $prop$ also states a visible attribute and the corpus carries category metadata. In that case, the candidates of the named category are selected by lookup and then ordered by the vision-language model on the attribute text (\cref{app:attr}).

\paragraph{Routing without place labels.} The metadata filter requires a country label and a city label on every gallery patch, where the gallery is the set of patches being searched. For patches without labels, we add a learned geographic router that predicts the place of a patch from its image embedding.
Inferring missing labels from features in this way follows pseudo-labelling approaches used in semi-supervised retrieval~\cite{ding2019feature}. The router consists of two linear classifiers on the frozen image embeddings already stored in the index: one over the 140 corpus countries and one over the cities with at least 50 labelled training patches. Both classifiers are trained on labelled patches. A labelled patch is kept or dropped by the metadata filter as before. An unlabelled patch instead receives a score that adds, to its image-text similarity, the weighted log-probabilities that the router assigns to the country and the city of the query. For a query $q$ with resolved country $c_q$ and city $m_q$, the score of an unlabelled patch $x$ is
\begin{equation}
s(q,x)=\cos\!\big(\mathbf{t}_q,\mathbf{v}_x\big)+\lambda_{c}\log p\big(c_q\mid \mathbf{v}_x\big)+\lambda_{m}\log p\big(m_q\mid \mathbf{v}_x\big),
\label{eq:router}
\end{equation}
where $\mathbf{t}_q$ is the text embedding of $prop$ (the category text) and $\mathbf{v}_x$ is the image embedding of $x$. The city term is dropped when the query names no city or names a city that the classifier does not cover. The weights $\lambda_c$ and $\lambda_m$ are chosen on a development half of the queries. The router needs no additional encoder pass. It also lets one index serve galleries in which only some of the patches carry place labels (\cref{ssec:exp_geo}).

\paragraph{Unified scorer.} The filter, lookup, and ranking steps above are special cases of one scorer, which adds the log-probabilities that a patch matches the place, the category, and the attribute of the query. Let $\ell_q$, $k_q$, and $a_q$ denote the place, category, and attribute of $q$, and let $g_x$, $r_x$, and $\mathbf{v}_x$ denote the place label, category record, and embedding stored for patch $x$. Patches are then ranked by
\begin{equation}
s_{\mathrm{P}}(q,x)=\log P\big(\ell_q\mid g_x,\mathbf{v}_x\big)+\log P\big(k_q\mid r_x,\mathbf{v}_x\big)+\log P\big(a_q\mid \mathbf{v}_x\big).
\label{eq:prob}
\end{equation}
Each term takes one of two forms. When a label or record is stored, it is taken as certain, so its probability becomes an indicator. This case gives the metadata filter and the category lookup. When a label or record is missing or not used, the probability is a calibrated value computed from $\mathbf{v}_x$. For the category and the attribute, it is obtained from the image-text similarity. For the place, it is the probability that the router of \cref{eq:router} assigns to the queried place (\cref{app:prob}).

\subsection{Vision-Language Model}
\label{ssec:training}

The vision-language model ranks the candidates inside the selected shard. It is fine-tuned on the training split of \oursdata{} (\cref{ssec:exp_impl}). Any CLIP-style dual encoder can be plugged into the pipeline without architectural changes. We fine-tune and evaluate CLIP and SigLIP2 (\cref{sec:experiments}).

\section{Dataset}
\label{sec:dataset}

\oursdata{} provides geographically grounded supervision for EO vision-language learning. Instead of pairing satellite imagery with short labels or generic descriptions, we ground each patch in the POIs that fall inside it and generate captions that state both what is visible and where the patch lies. This section describes how the dataset is sourced, filtered, and captioned, and then reports its statistics.

\input{arxiv/figures/fig_pipeline}

\subsection{Data Sourcing}
\label{ssec:curation}

We build \oursdata{} from two publicly accessible sources, one for imagery and one for place information. For imagery, we use the Core-Five multi-sensor satellite archive~\cite{gajeshladhar_corefive_2025}. We take its sub-metre high-resolution RGB layer, which provides global coverage. According to its maintainer, this layer is assembled from Google Earth imagery and, for part of the United States, aerial imagery from the National Agriculture Imagery Program (NAIP).
For place and category information, we use the Foursquare Open Source Places database~\cite{foursquare2024osplaces}, a crowdsourced catalogue of over 100 million POIs. Each POI includes coordinates, a country, a locality, and a hierarchical activity label such as \texttt{Arts \& Entertainment > Stadium > Soccer Stadium}.
We combine the two sources as follows. Each Core-Five tile, hereafter called a source scene, is associated with the POI annotations located within it. We then extract non-overlapping $512 \times 512$ patches to form the candidate pool, and we keep a patch only if at least one POI falls inside it. The released corpus draws on 26,751 source scenes.

\paragraph{Data licensing.} \oursdata{} and \oursbench{} are released under CC BY-NC 3.0, the license of Core-Five, and the fine-tuned models under CC BY-NC 4.0, for non-commercial research use. The POI fields derive from Foursquare Open Source Places (Apache 2.0). Imagery in all figures and in the released patches is via Core-Five.

\subsection{Quality Filtering}
\label{ssec:filtering}

Quality filtering (\cref{fig:filtering}) removes three kinds of unusable patches from the candidate pool: unreadable files, blank (all-black or all-white) patches, and patches with static-like sensor noise. Blank and noisy patches are detected with intensity, entropy, and edge statistics, followed by a ResNet-18 noise classifier. Of the 467,384 candidate patches, 464,553 remain and are captioned (2,831 removed, 0.6\%).

\subsection{Caption Generation}
\label{ssec:captioning}

We generate the captions automatically with the open-weight InternVL3-38B model~\cite{zhu2025internvl3}, conditioned on the POI metadata. The model receives the image and the POI fields (name, category, country, locality) and writes one caption of the form ``\textit{a satellite image of [CATEGORY] with [ATTRIBUTES] in [LOCATION].}'' The three slots are filled in different ways. The [LOCATION] slot is filled from the metadata rather than inferred from the image, and the place in every released caption matches the stored city and country fields exactly. The category is written by the model from the Foursquare category, and the attribute phrases are generated text, which we assess through human evaluation. The prompt does not allow POI names in the caption, which removes a name-matching shortcut. The models in \cref{sec:experiments} were trained on the released captions. The reference prompt is given in \cref{supp:prompt}, and example captions are given in \cref{supp:qual}.

\paragraph{Human validation.} We validated the captions with human evaluations on more than 5,000 samples randomly selected from the dataset. Each image was presented to at least four human evaluators, and the scores were averaged. We used two settings. In the first setting, evaluators saw an image-caption pair and rated the quality and relevance of the caption from 1 to 10. The average rating, expressed as a percentage of the maximum, was 84.97\%. In the second setting, evaluators saw one image and four captions, one correct and three selected randomly from the dataset, and were asked to select the correct caption. They selected the correct caption in 82.61\% of cases on average, against a chance level of 25\%.

\subsection{Dataset Statistics}
\label{ssec:stats}

\begin{table}[t]
\centering
\small
\setlength{\tabcolsep}{5pt}
\begin{minipage}[t]{0.48\linewidth}
\centering
\begin{tabular}[t]{@{}lr@{}}
\toprule
\textbf{Property} & \textbf{Value} \\
\midrule
Image-caption pairs & 464,553 \\
Source scenes & 26,751 \\
Patch size (px) & $512{\times}512$ RGB \\
Countries & 140 \\
Country-city pairs & 2,460 \\
Unique captions & 272,929 \\
Words / caption (no prefix) & 10.4 \\
Vocabulary (w/o place names) & 3,823 (1,040) \\
Top-10 countries' share & 60.5\% \\
\bottomrule
\end{tabular}
\end{minipage}\hfill
\begin{minipage}[t]{0.48\linewidth}
\centering
\begin{tabular}[t]{@{}lrr@{}}
\toprule
\textbf{Category} & \textbf{Patches} & \textbf{\%} \\
\midrule
Residential & 150,755 & 32.5 \\
Park & 119,119 & 25.6 \\
Commercial & 81,943 & 17.6 \\
Urban & 50,549 & 10.9 \\
Water & 20,024 & 4.3 \\
Vegetated area & 13,163 & 2.8 \\
Industrial & 13,042 & 2.8 \\
Forest & 7,730 & 1.7 \\
Agricultural & 4,582 & 1.0 \\
Transportation & 3,646 & 0.8 \\
\bottomrule
\end{tabular}
\end{minipage}
\caption{\textbf{\oursdata statistics.} Left: corpus-level properties. Word counts exclude the fixed ``a satellite image of'' prefix, and the vocabulary is counted over case-folded word tokens. Right: number and share of patches in each of the ten scene categories stored with each patch.}
\label{tab:stats}
\end{table}

\oursdata{} contains 464,553 image-caption pairs spanning 140 countries, 2,435 city names, and 2,460 country-city pairs (\cref{tab:stats}).
After the fixed prefix ``a satellite image of'', the captions have a mean length of 10.4 words and a median of 10.

Several existing datasets report geographically uneven coverage, with high-resolution imagery concentrated in the United States and Europe~\cite{wang2024skyscript} or sparse coverage of several regions~\cite{zhang2024rs5m}. \oursdata{} spans 140 countries across all six inhabited continents, with Asia contributing 39.6\% of the patches and North America 28.2\% (\cref{fig:coverage}). The ten most frequent countries contribute 60.5\% of the patches, and the US alone contributes 19.7\%. This distribution follows the coverage of the POI source. More statistics are in \cref{supp:stats}.

\input{arxiv/figures/fig_coverage}

\subsection{Comparison with Prior Large-Scale EO Image-Text Datasets}
\label{ssec:comparison}

\begin{table}[t]
\centering
\small
\setlength{\tabcolsep}{4.5pt}
\begin{tabular}{@{}llrlll@{}}
\toprule
\textbf{Dataset} & \textbf{Year} & \textbf{Pairs} & \textbf{GSD (m)} & \textbf{Coverage} & \textbf{Text source} \\
\midrule
RSTeller~\cite{ge2025rsteller} & 2024 & 2.6M & 0.6 & USA & LLM from OSM metadata \\
RS5M~\cite{zhang2024rs5m} & 2024 & 5.0M & variable & global & web text + BLIP-2 \\
SkyScript~\cite{wang2024skyscript} & 2024 & 2.6M & 0.1-30 & global & OSM tags \\
ChatEarthNet~\cite{yuan2024chatearthnet} & 2024 & 173K & 10 & global & GPT-3.5/GPT-4V \\
LHRS-Align~\cite{muhtar2024lhrs} & 2024 & 1.15M & 1 & global & OSM + LLM \\
Git-10M~\cite{liu2025text2earth} & 2025 & 10M & 0.5-128 & global & GPT-4o \\
GAIA~\cite{zavras2026gaia} & 2025 & 201K & variable & global & GPT-4o + web articles \\
\midrule
\hl \textbf{\oursdata (ours)} & 2026 & 464,553 & sub-metre & 140 countries & open VLM + Foursquare POIs \\
\bottomrule
\end{tabular}
\caption{\textbf{Large EO image-text datasets.} Each row is one dataset, with its year, number of image-text pairs, resolution, geographic coverage, and the source of its text. GSD: ground sample distance (metres per pixel); OSM: OpenStreetMap. \oursdata{} is highlighted.}
\label{tab:dataset_comparison}
\end{table}

\Cref{tab:dataset_comparison} compares \oursdata{} with recent large-scale EO image-text datasets. These datasets have advanced EO vision-language learning, but most of them do not state the place in their captions. In contrast, every \oursdata{} caption is anchored to a named city and country copied from metadata (\cref{ssec:captioning}), so the place cannot be hallucinated. With 464,553 pairs, \oursdata{} is suited by its grounding to retrieval tasks in which both visual similarity and place relevance matter.

\section{Experiments}
\label{sec:experiments}

We evaluate our fine-tuned models on three tasks. We first test whether the training data and fine-tuning recipe improve general visual recognition, using zero-shot scene classification on seven EO benchmarks (\cref{ssec:exp_cls}). We then evaluate unconstrained cross-modal retrieval on standard EO retrieval benchmarks (\cref{ssec:exp_ret}). Finally, we evaluate place-constrained text-to-image retrieval on \oursbench{} (\cref{ssec:exp_geo}), where each query combines a place constraint with a category.

\subsection{Implementation Details}
\label{ssec:exp_impl}

\paragraph{Training data.} \oursdata{} is built from POIs, so its categories follow where people go. Residential and Park cover 58.1\% of the patches, whereas Agricultural and Transportation together cover under 2\% (\cref{tab:stats}). Standard EO benchmarks such as EuroSAT and FMoW are instead dominated by rural, agricultural, natural, and infrastructure scenes. We train on the \oursdata{} training split only (419,554 image-caption pairs). It is scene-disjoint from the \oursdata{} validation split, that is, the two splits share no source scene.

\paragraph{Models and training.} We fine-tune two backbones: CLIP ViT-L/14 at 224\,px~\cite{radford2021learningtransferablevisualmodels} and SigLIP2-L/16 at 512\,px~\cite{tschannen2025siglip}. Each model is initialised from its public checkpoint and fine-tuned on the \oursdata{} training split with a multi-positive contrastive loss in the native form of the model: softmax for CLIP and sigmoid for SigLIP2. In this loss, captions of the same source scene count as positives. We call the two resulting models CLIP-(Ours) and SigLIP2-(Ours). For each model, the checkpoint after the third epoch is used for every task. The configuration of each model is given in \cref{tab:train_config}. The two models share the same training data, captions, grouping of positives by source scene, learning rate, batch size, and schedule. They differ only in the initial checkpoint, its native input resolution, and the form of the loss. Caption content is compared under controlled settings in \cref{app:ablation}, and full settings are listed in \cref{supp:training}. \Cref{fig:gains} summarises the effect of fine-tuning on the evaluations of this section.

\input{arxiv/figures/fig_gains}

\paragraph{Baselines.} We compare three groups of models: general-purpose
vision-language models, EO-specific models, and our own
fine-tuned variants. The general-purpose models are the pretrained CLIP ViT-L/14, SigLIP-L/16 at 384\,px~\cite{zhai2023sigmoid}, and SigLIP2-L/16. The EO-specific models are
CLIP-laion-RS, SkyCLIP-30, and SkyCLIP-50~\cite{wang2024skyscript}, GeoRSCLIP~\cite{zhang2024rs5m}, Git-RSCLIP~\cite{liu2025text2earth},
RemoteCLIP~\cite{liu2024remoteclip}, and MS-CLIP~RGB~\cite{marimo2025beyond}.
All models are evaluated under one protocol. All except MS-CLIP are run with our released code in one software environment (PyTorch 2.6, Transformers 5.0). An exact and perceptual near-duplicate search found no images shared between the training data and the nine external evaluation sets (\cref{app:overlap}).

\subsection{Zero-Shot Scene Classification}
\label{ssec:exp_cls}

\begin{table}[t]
\centering
\footnotesize
\setlength{\tabcolsep}{3.2pt}
\resizebox{\linewidth}{!}{%
\begin{tabular}{@{}lcccccccc@{}}
\toprule
\textbf{Model} & \textbf{AID} & \textbf{EuroSAT} & \textbf{FMoW} & \textbf{MillionAID} & \textbf{NWPU} & \textbf{PatternNet} & \textbf{RSI-CB256} & \textbf{Mean} \\
\midrule
\multicolumn{9}{@{}l}{\textit{Pretrained general-purpose}} \\
CLIP ViT-L/14 & 67.80 & 39.26 & 27.21 & 56.97 & 66.38 & 72.08 & 42.89 & 53.23 \\
SigLIP-L/16 (384) & 71.05 & 26.67 & 28.54 & 66.62 & 69.10 & 68.70 & 39.11 & 52.83 \\
SigLIP2-L/16 (512) & 72.50 & 26.74 & \textbf{36.05} & \underline{74.81} & 74.13 & 75.68 & 49.35 & 58.47 \\
\midrule
\multicolumn{9}{@{}l}{\textit{EO-specific}} \\
MS-CLIP RGB (ViT-B/16)$^{\S}$ & 61.60 & 27.52 & 20.31 & 49.43 & 57.96 & 59.92 & 31.20 & 43.99 \\
RemoteCLIP ViT-L/14 & \underline{81.40} & 38.33 & 19.88 & 52.31 & \textbf{79.75} & 67.31 & 50.16 & 55.59 \\
SkyCLIP-30 ViT-L/14 & 70.35 & \underline{50.56} & 27.44 & 64.15 & 68.67 & 77.82 & 52.65 & 58.80 \\
SkyCLIP-50 ViT-L/14 & 70.65 & 48.67 & 28.76 & 67.29 & 71.09 & \underline{80.93} & 50.95 & \underline{59.76} \\
CLIP-laion-RS ViT-L/14 & 71.50 & 50.30 & 28.53 & 60.07 & 69.92 & 73.30 & 47.63 & 57.32 \\
GeoRSCLIP ViT-L/14$^{\ddagger}$ & 72.40 & \textbf{57.22} & (50.52) & (66.18) & 74.35 & 80.90 & \textbf{54.31} & (65.13) \\
Git-RSCLIP L/16 (256)$^{\ddagger}$ & \textbf{88.15} & 36.96 & 22.75 & (79.70) & (90.16) & (93.05) & (92.14) & (71.85) \\
\midrule
\multicolumn{9}{@{}l}{\textit{Fine-tuned (ours)}} \\
\hl CLIP-(Ours) & 67.40 \dn{0.40} & 41.70 \up{2.44} & 27.95 \up{0.74} & 64.67 \up{7.70} & 69.74 \up{3.36} & 73.82 \up{1.74} & 48.15 \up{5.25} & 56.20 \up{2.98} \\
\hl SigLIP2-(Ours) & 73.85 \up{1.35} & 36.44 \up{9.70} & \underline{33.30} \dn{2.75} & \textbf{79.00} \up{4.19} & \underline{76.01} \up{1.88} & \textbf{81.83} \up{6.15} & \underline{53.27} \up{3.92} & \textbf{61.96} \up{3.49} \\
\bottomrule
\end{tabular}}
\caption{\textbf{Zero-shot scene classification.} Rows are models, columns are the seven benchmarks and their mean, and each entry is top-1 accuracy (\%). Bold marks the best and underline the second-best value in each column. The small coloured numbers in our rows give the change relative to the same pretrained model. All rows are evaluated with one protocol: the prompt ``a satellite image of \{class\}'', bfloat16 weights, each model's native resolution, and the full evaluation splits. The OpenCLIP checkpoints (RemoteCLIP, SkyCLIP, CLIP-laion-RS, GeoRSCLIP) are loaded with the QuickGELU activation of the OpenAI weights they were initialised from. Numbers under our protocol can differ from those reported elsewhere (\eg, SkyCLIP-30 averages 59.91 and CLIP-laion-RS 57.87 in~\cite{wang2024skyscript}). $^{\S}$Evaluated with the MS-CLIP code under the same protocol. $^{\ddagger}$Entries in parentheses are in-domain and excluded from the rankings. The RS5M training data of GeoRSCLIP~\cite{zhang2024rs5m} contains FMoW and MillionAID images. The Git-10M training data of Git-RSCLIP~\cite{liu2025text2earth} names MillionAID, RSI-CB, and GeoPile as sources, and GeoPile contains NWPU-RESISC45 and PatternNet.}
\label{tab:cls}
\end{table}

We evaluate top-1 zero-shot classification accuracy on seven widely used EO benchmarks: AID~\cite{xia2017aid}, EuroSAT~\cite{helber2019eurosat}, FMoW~\cite{christie2018functional}, MillionAID~\cite{long2021creating}, NWPU-RESISC45~\cite{cheng2017remote}, PatternNet~\cite{zhou2018patternnet}, and RSI-CB256~\cite{li2017rsi}. Among the models without in-domain entries in \cref{tab:cls}, SigLIP2-(Ours) achieves the best mean accuracy ($61.96\%$). This is $+3.49$\,pp over the pretrained SigLIP2. CLIP-(Ours) gains $+2.98$\,pp over the pretrained CLIP.

Two EO-specific models have a higher mean accuracy, and the training data of both includes some of the seven benchmarks. Git-RSCLIP has the highest mean (71.85\%), with four of the seven benchmarks among the sources of its training data, and GeoRSCLIP (65.13\%) is trained on FMoW and MillionAID images. Both are also trained on far more EO image-text data than our models: 10M pairs for Git-10M and 5M for RS5M, against 419,554 for the \oursdata{} training split. Neither reports deduplication against the evaluation sets. In \cref{tab:cls}, the benchmarks contained in the training data of these two models are shown in parentheses. Their remaining entries are zero-shot according to their authors.

SigLIP2-(Ours) gains most on EuroSAT ($+9.70$\,pp), where the pretrained SigLIP2 scores 26.7\% under our protocol, which uses the single prompt ``a satellite image of \{class\}''. The improvement is not confined to this benchmark. Over the other six benchmarks, the mean gain is $+2.46$\,pp for SigLIP2 and $+3.07$\,pp for CLIP, and SigLIP2-(Ours) averages 66.2\% against 63.8\% for the pretrained SigLIP2 (\cref{tab:cls}). On FMoW, which is rich in agricultural and rural scenes that are rare in \oursdata{}, the change is $+0.74$\,pp for CLIP-(Ours) and $-2.75$\,pp for SigLIP2-(Ours).

Caption content also contributes. We measure this in a controlled ablation that fine-tunes SigLIP2 on identical \oursdata{} images with three caption variants, at a lower learning rate (\cref{app:ablation}). The model improves on the pretrained SigLIP2 by 1.0\,pp with category-only captions, 1.6\,pp with the place names removed, and 2.2\,pp with full captions (59.43\%, 60.07\%, and 60.71\%). The sampling uncertainty of the test sets is small relative to the mean changes of the two fine-tuned models: the 95\% intervals on the seven-benchmark mean change are $\pm0.59$\,pp for SigLIP2 and $\pm0.63$\,pp for CLIP (\cref{app:uncertainty}).

\subsection{Cross-Modal Retrieval}
\label{ssec:exp_ret}

We evaluate unconstrained cross-modal retrieval on RSICD~\cite{lu2017exploring} and RSITMD~\cite{yuan2022exploring}. Following prior work~\cite{wang2024skyscript}, we report the mean of Recall@1, @5, and @10 for image-to-text (I$\to$T) and text-to-image (T$\to$I) retrieval. We also report the average of this mean recall across the two directions and datasets.

\begin{table}[t]
\centering
\small
\setlength{\tabcolsep}{5pt}
\begin{tabular}{@{}lccccc@{}}
\toprule
 & \multicolumn{2}{c}{\textbf{RSICD}} & \multicolumn{2}{c}{\textbf{RSITMD}} & \\
\cmidrule(lr){2-3}\cmidrule(lr){4-5}
\textbf{Model} & \textbf{I$\rightarrow$T} & \textbf{T$\rightarrow$I} & \textbf{I$\rightarrow$T} & \textbf{T$\rightarrow$I} & \textbf{Mean} \\
\midrule
\multicolumn{6}{@{}l}{\textit{Pretrained general-purpose}} \\
CLIP ViT-L/14 & 19.91 & 13.88 & 27.29 & 24.18 & 21.31 \\
SigLIP-L/16 (384) & 27.94 & 21.59 & 34.00 & 31.30 & 28.71 \\
SigLIP2-L/16 (512) & 30.47 & 24.28 & 38.20 & 37.03 & 32.49 \\
\midrule
\multicolumn{6}{@{}l}{\textit{EO-specific}} \\
MS-CLIP RGB (ViT-B/16)$^{\S}$ & 22.36 & 17.25 & 28.98 & 28.28 & 24.22 \\
RemoteCLIP ViT-L/14$^{\ddagger}$ & (37.05) & (36.08) & (46.02) & (49.07) & (42.05) \\
SkyCLIP-30 ViT-L/14 & 23.67 & 19.70 & 30.01 & 30.64 & 26.01 \\
SkyCLIP-50 ViT-L/14 & 20.61 & 19.84 & 29.28 & 31.03 & 25.20 \\
CLIP-laion-RS ViT-L/14 & 22.48 & 18.38 & 30.16 & 29.68 & 25.18 \\
GeoRSCLIP ViT-L/14 & 31.11 & 26.07 & 36.87 & 35.71 & 32.44 \\
Git-RSCLIP L/16 (256) & \textbf{34.89} & \textbf{33.88} & \textbf{40.12} & \textbf{42.99} & \textbf{37.97} \\
\midrule
\multicolumn{6}{@{}l}{\textit{Fine-tuned (ours)}} \\
\hl CLIP-(Ours) & 21.74 \up{1.83} & 18.82 \up{4.94} & 30.31 \up{3.02} & 30.77 \up{6.59} & 25.41 \up{4.10} \\
\hl SigLIP2-(Ours) & \underline{32.72} \up{2.26} & \underline{29.10} \up{4.83} & \underline{38.57} \up{0.37} & \underline{39.30} \up{2.27} & \underline{34.92} \up{2.43} \\
\bottomrule
\end{tabular}
\caption{\textbf{Zero-shot cross-modal retrieval} on the RSICD and RSITMD test splits. Rows are models, and columns give image-to-text (I$\rightarrow$T) and text-to-image (T$\rightarrow$I) retrieval on each dataset and the mean of the four. Each entry is the mean of Recall@1, @5, and @10 (\%) for one direction, following~\cite{wang2024skyscript}. Bold marks the best and underline the second-best value in each column. The small coloured numbers in our rows give the change relative to the same pretrained model. $^{\ddagger}$RemoteCLIP is trained on these datasets, so its results are in-domain and shown in parentheses, and it is excluded from the rankings. GeoRSCLIP~\cite{zhang2024rs5m} and Git-RSCLIP~\cite{liu2025text2earth} do not list RSICD or RSITMD among their training sources. $^{\S}$Evaluated with the MS-CLIP code under the same protocol. All other rows use our released code, which lower-cases text for SigLIP2 (\cref{app:padding}).}
\label{tab:retrieval}
\end{table}

Among models that are not trained on RSICD or RSITMD, SigLIP2-(Ours) achieves the second-best mean recall ($34.92\%$, \cref{tab:retrieval}), after Git-RSCLIP ($37.97\%$), which is trained on more than twenty times as many image-text pairs. Both fine-tuned models improve overall mean recall over their pretrained counterparts. The changes are $+4.10$\,pp for CLIP (95\% paired bootstrap interval over test queries $[3.27, 4.92]$) and $+2.43$\,pp for SigLIP2 ($[1.61, 3.26]$; \cref{app:uncertainty}).

The gains are largest in the text-to-image direction, which is the direction that \ours{} uses for search. Text-to-image retrieval improves by 2-7\,pp in all four model-dataset cases, while image-to-text retrieval improves by 0.4-3.0\,pp. This pattern is consistent with the form of our training captions. They are short and templated, so they resemble retrieval queries more closely than the long, varied human captions that are ranked in the image-to-text direction.

Overall, each fine-tuned model improves both mean classification accuracy and mean recall with a single checkpoint. In contrast, several existing approaches trade one task against the other~\cite{marimo2025beyond} or train separate models for each task~\cite{wang2024skyscript}.

\subsection{Place-Constrained Retrieval}
\label{ssec:exp_geo}

\begin{table}[t]
\centering
\small
\setlength{\tabcolsep}{6pt}
\begin{tabular}{@{}lrrrrl@{}}
\toprule
\textbf{Stage} & \textbf{Queries} & \textbf{w/ positives} & \textbf{Rate} & \textbf{Relevant pairs} & \textbf{Example query} \\
\midrule
Country & 2,129 & 1,281 & 60.2\% & 1,342,751 & \textit{Commercial in Kosovo} \\
City & 19,502 & 1,815 & 9.3\% & 376,736 & \textit{Residential in Luanda, Angola} \\
Specialized & 1,839 & 1,358 & 73.8\% & 10,958 & \textit{Red roof residential in Wanju, South Korea} \\
\midrule
Overall & 23,470 & 4,454 & 19.0\% & 1,730,445 & \\
\bottomrule
\end{tabular}
\caption{\textbf{\oursbench composition.} Each row is one benchmark stage, with its number of queries and an example query, and the last row gives the totals. \emph{w/ positives}: queries with at least one relevant patch; \emph{Rate}: their share of the stage's queries. The specialized example is shown with its fine-grained label (\textit{red roof}); the query text states the generic category (\textit{Residential}), and its relevant patches are those with the fine-grained label.}
\label{tab:bench_stats}
\end{table}

The \oursbench{} task starts from a natural-language query that names a category and a place. The goal is to rank all 464,553 \oursdata{} patches so that patches of that category from that place appear first. Queries are generated from templates over (place, category) pairs, such as ``\textit{Residential in Luanda, Angola}''. They are organised in three stages (\cref{tab:bench_stats}): country (2,129 queries), city (19,502), and specialized (1,839). A patch is relevant if it meets two conditions. Its country (and city, when specified) must match the query, and its stored category must fall in the query's category group, a set of semantically related source labels. Specialized queries differ in one respect: the displayed text uses a generic category, while relevance follows fine-grained source labels such as \textit{red roof}.

Ranking metrics are averaged over the 4,454 queries with positives (queries with at least one relevant patch). The remaining 19,016 queries name a country (3,735) or a city (14,345) without imagery in the corpus, or a place that has no patch of the requested category (936). The route assigned by the deterministic parser identifies most of these queries. Over all 23,470 queries, the parser sends every query naming a corpus country (19,735) to that country and every query naming an absent country (3,735) to global search. It sends 14,338 of the 14,345 absent-city queries to the country shard, the subset of the index that holds the patches of that country. In both cases, the route itself records that the named country or city is missing from the corpus. Thus 95\% of the queries without positives are identified from the route alone, without any model. The remaining queries are analysed in \cref{app:allqueries}.

Two properties of the benchmark determine how we report results. First, relevance comes from the same POI-derived metadata that shaped the captions, so we always report metadata-only baselines next to the vision-language models. Second, about 90\% of the corpus also appears in the training split, so results on \oursbench{} measure ranking over a known collection. Construction details are given in \cref{supp:benchmark}. We report nDCG@10 (normalised discounted cumulative gain over the top ten results) as the primary metric, together with mAP@10, Recall@10, Success@10, Precision@10 (P@10), and MRR@10 (\cref{app:metrics}).

\begin{table}[t]
\centering
\small
\setlength{\tabcolsep}{5pt}
\begin{tabular}{@{}lcccccc@{}}
\toprule
\textbf{Ranker within shard} & \textbf{nDCG} & \textbf{mAP} & \textbf{Recall} & \textbf{Success} & \textbf{P} & \textbf{MRR} \\
\midrule
\multicolumn{7}{@{}l}{\textit{Metadata only (no pixels)}} \\
Random order & 0.282 & 0.192 & 0.161 & 0.673 & 0.246 & - \\
Exact POI/category match & 0.593 & 0.549 & 0.236 & 0.769 & 0.515 & - \\
POI/category lexical match & \textbf{0.626} & \textbf{0.587} & \textbf{0.246} & 0.779 & \textbf{0.545} & - \\
\midrule
\multicolumn{7}{@{}l}{\textit{Vision-language rankers}} \\
CLIP ViT-L/14 & 0.463 & 0.364 & 0.210 & 0.785 & 0.403 & 0.566 \\
\hl CLIP-(Ours) & 0.497 & 0.401 & 0.222 & 0.788 & 0.431 & 0.595 \\
RemoteCLIP ViT-L/14 & 0.449 & 0.356 & 0.205 & 0.760 & 0.392 & 0.546 \\
SigLIP-L/16 & 0.457 & 0.360 & 0.211 & 0.766 & 0.395 & 0.561 \\
SigLIP2-L/16 & 0.498 & 0.403 & 0.223 & 0.790 & 0.431 & 0.600 \\
\hl SigLIP2-(Ours) & 0.513 & 0.419 & 0.231 & \textbf{0.792} & 0.445 & \textbf{0.608} \\
\bottomrule
\end{tabular}
\caption{\textbf{Place-constrained retrieval on \oursbench.} Each row is one way of ranking the patches inside the selected shard. All rows use the same country+city routing and differ only in this ranking. Columns report the metrics at cut-off 10 (P: precision), averaged over the 4,454 queries with positives. The metadata-only rankers use the query's category and the stored POI/category fields and never see pixels. Their scores are means over ten random tie-breaking orders (standard deviation $\le$0.007). SigLIP and SigLIP2 queries are padded to 64 tokens, the length these models are trained with, and SigLIP2 queries are lower-cased (\cref{app:padding}). Fine-tuned rows are highlighted, and bold marks the best value in each column.}
\label{tab:geo}
\end{table}

\Cref{tab:geo} compares rankers, the methods that order the candidates inside the selected shard. All rankers run under identical country+city routing, in which the parser resolves the place named in the query and the metadata filter keeps only the patches of that place. SigLIP2-(Ours) is the best vision-language ranker, with 0.513 nDCG@10.
Fine-tuning improves both backbones: CLIP by $+0.034$ nDCG@10 (95\% paired bootstrap interval [0.030, 0.039], \cref{tab:geo_deltas}) and SigLIP2 by $+0.015$ [0.011, 0.019]. For reference, random order within the shard gives 0.282. Inside a shard the place is fixed by the metadata filter, so these gains reflect better category-level image-text alignment. Apart from \cref{tab:geo,tab:geo_routing,tab:geo_deltas}, the analyses of the pipeline use the SigLIP-family rankers, in some tables with RemoteCLIP as a further baseline. The SigLIP2 gain persists, at $+0.025$, on a scene-disjoint gallery, which contains only patches from scenes that the fine-tuned models never saw in training (\cref{app:scenedisjoint}).

The metadata-only lexical ranker (row ``POI/category lexical match'' in \cref{tab:geo}) matches the query category against the stored POI/category fields. Within the same shards, it achieves 0.626 nDCG@10, above every vision-language model. This is expected, because relevance is defined from the same fields. Scores also depend on shard size and coverage (\cref{app:shardsize}).

\begin{table}[t]
\centering
\small
\setlength{\tabcolsep}{5pt}
\begin{tabular}{@{}lccc@{\hspace{14pt}}ccc@{}}
\toprule
 & \multicolumn{3}{c}{\textbf{Routing scope (overall)}} & \multicolumn{3}{c}{\textbf{Country+city routing, by stage}} \\
\cmidrule(lr){2-4}\cmidrule(l){5-7}
\textbf{Ranker} & \textbf{Global} & \textbf{Country} & \textbf{Country+city} & \textbf{Country} & \textbf{City} & \textbf{Specialized} \\
\midrule
POI/category lexical match & - & - & \textbf{0.626} & \textbf{0.901} & \textbf{0.837} & 0.084 \\
\midrule
CLIP ViT-L/14 & 0.0025 & 0.243 & 0.463 & 0.615 & 0.634 & 0.089 \\
\hl CLIP-(Ours) & 0.0028 & 0.261 & 0.497 & 0.674 & 0.674 & 0.093 \\
RemoteCLIP ViT-L/14 & 0.0024 & 0.238 & 0.449 & 0.604 & 0.616 & 0.078 \\
SigLIP-L/16 & 0.0020 & 0.246 & 0.457 & 0.629 & 0.615 & 0.084 \\
SigLIP2-L/16 & 0.0023 & 0.267 & 0.498 & 0.673 & 0.676 & 0.096 \\
\hl SigLIP2-(Ours) & 0.0023 & 0.273 & 0.513 & 0.700 & 0.689 & \textbf{0.102} \\
\bottomrule
\end{tabular}
\caption{\textbf{Routing ablation on \oursbench.} Rows are rankers and each entry is nDCG@10. Left: the same rankers search the whole corpus (global), the shard of the queried country, or the country+city shard. Right: the country+city routing result is broken down by benchmark stage. \Cref{tab:spec_explicit} reports the specialized stage with the fine-grained label stated in the query.}
\label{tab:geo_routing}
\end{table}

\paragraph{Routing ablation.} We next measure what each level of routing contributes (\cref{tab:geo_routing}). With global search over all 464,553 patches, nDCG@10 is at most 0.003 for every model. The reason is that the ranker embeds only the query's category and never sees the place name, so this setting isolates the category ranker. The country filter raises nDCG@10 to 0.24-0.27. The country+city filter, applied when the query names a city, raises it to 0.45-0.51. Both filters use the stored country and city fields of each patch, which also define relevance. Routing also cuts the median ranking time per query by a factor of 4-5 (\cref{app:efficiency}).

\paragraph{Specialized and attribute queries.} Specialized queries are scored against a fine-grained label. When the query text states this label (\eg, ``\textit{red roof in Wanju, South Korea}''), the rankers obtain 0.18-0.23 nDCG@10 on the specialized stage (\cref{tab:spec_explicit}). The Specialized column of \cref{tab:geo_routing} instead measures an under-specified query, in which the text states only the generic category. All rankers, including the metadata-only lexical ranker, score 0.078-0.102 there, because relevance depends on fine-grained labels that the displayed text does not contain.

Attribute queries add an attribute to the category (\eg, ``\textit{Residential with swimming pool in Brasilia, Brazil}''). For these queries, relevance is defined from the metadata category and the attribute phrases of the released captions on the scene-disjoint gallery. We answer them with a three-level cascade: the metadata filter, a metadata category lookup, and vision-language ordering on the attribute text. The cascade achieves 0.60-0.66 nDCG@10, compared with 0.425 for the category lookup alone and 0.40-0.47 for the vision-language ranker over the place shard alone (\cref{app:attr}). The gain holds for all three rankers.

\paragraph{Do the fine-tuned models learn place?} The metadata filter does not require the ranker to know where a patch lies. We therefore test place knowledge separately, on scene-disjoint patches that no fine-tuned model saw (\cref{app:geoprobe}). Each model is asked to name the country of a patch among the 140 corpus countries. SigLIP2-(Ours) reaches 53.4\% top-1 accuracy against 23.9\% ($+29.4$\,pp $[28.8, 30.1]$; top-5 83.4\% against 50.2\%), and CLIP-(Ours) obtains 55.4\% against 26.2\% ($+29.2$\,pp $[28.6, 29.9]$).

A linear probe on frozen embeddings shows the same pattern ($+3.6$\,pp for CLIP and $+4.8$\,pp for SigLIP2). The same holds for retrieval, where the scene-disjoint gallery is ranked against ``a satellite image in \{country\}.'' and P@10 rises from 0.31 to 0.46 for SigLIP2 (\cref{tab:t2place}). City-level results are in \cref{app:geoprobe}.

A controlled comparison on identical images measures the effect of the place names. SigLIP2 fine-tuned on \oursdata{} with full captions achieves 25.3\% top-1 accuracy, against 20.0\% with the place names removed ($+5.3$\,pp $[4.2, 6.5]$) and 23.7\% with category-only captions ($+1.7$\,pp $[0.7, 2.7]$). This comparison uses the ablation settings of \cref{app:ablation}. Under the main training settings, country recognition is higher: SigLIP2-(Ours) reaches 53.4\% country top-1 accuracy.

The scene-disjoint patches lie close to training patches on the ground: 47\% of them overlap a training patch and 97\% lie within 1\,km of one. The SigLIP2 gain is similar on patches that do not overlap a training patch and on patches that do ($+28.2$\,pp and $+30.8$\,pp; \cref{app:spatial}).

\begin{table}[t]
\centering
\small
\setlength{\tabcolsep}{5pt}
\begin{tabular}{@{}lcc@{\hspace{12pt}}cc@{\hspace{12pt}}cc@{}}
\toprule
 & \multicolumn{2}{c}{\textbf{No place labels, no router}} & \multicolumn{2}{c}{\textbf{Country level}} & \multicolumn{2}{c}{\textbf{Country+city level}} \\
\cmidrule(lr){2-3}\cmidrule(lr){4-5}\cmidrule(l){6-7}
\textbf{Ranker} & \textbf{Category} & \textbf{Place in text} & \textbf{Router} & \textbf{Filter} & \textbf{Router} & \textbf{Filter} \\
\midrule
SigLIP-L/16 & 0.005 & 0.050 & 0.277 & 0.393 & 0.378 & 0.594 \\
SigLIP2-L/16 & 0.006 & 0.080 & 0.323 & 0.420 & 0.432 & 0.636 \\
\hl SigLIP2-(Ours) & 0.005 & \textbf{0.184} & \textbf{0.351} & \textbf{0.437} & \textbf{0.475} & \textbf{0.660} \\
\bottomrule
\end{tabular}
\caption{\textbf{Routing without place labels.} Rows are rankers, and each entry is nDCG@10 on the scene-disjoint gallery for the test half of the queries. \emph{Category}: the whole gallery is ranked with the category text. \emph{Place in text}: the whole gallery is ranked with the full query text (category and place), using the better of two templates, selected on the development half. \emph{Router}: the learned router of \cref{ssec:vectordb}, which uses no place label of any gallery patch. \emph{Filter}: the metadata filter on the stored place labels. The router is trained on labelled patches from other source scenes of largely the same cities (\cref{app:router}).}
\label{tab:router}
\end{table}

\paragraph{Routing without place labels.} Ranking the whole gallery with the place in the query text gives at most 0.184 nDCG@10 (\cref{tab:router}). The learned router of \cref{ssec:vectordb} instead predicts each patch's place from its stored image embedding, closing most of the gap to the metadata filter without reading any gallery place label.

We evaluate the router with the three rankers of \cref{tab:router}: pretrained SigLIP and SigLIP2, and SigLIP2-(Ours). On the scene-disjoint gallery, it reaches 0.28-0.35 nDCG@10 at country level and 0.38-0.48 with the city classifier. We express these scores as a share of the gain each metadata filter gives over category-text ranking of the whole gallery. The router recovers 70-80\% of the country filter's gain and 63-72\% of the country+city filter's gain, whereas a router trained on permuted labels gives no gain. The router thus complements, rather than replaces, the metadata filter. Fine-tuning raises router scores by 0.03-0.04 for SigLIP2.

The router also serves galleries in which only some patches carry place labels. When a random half of the gallery scenes lose their labels, we filter the labelled patches and route the unlabelled ones. This keeps SigLIP2-(Ours) at 0.562 nDCG@10, against 0.431 for the filter alone and 0.660 with all labels (\cref{tab:router_partial}).

We also evaluate the unified scorer of \cref{eq:prob} on galleries in which the place labels of a share of the scenes are hidden, while the category records are kept. We compare it with a hard route, which assigns each unlabelled patch to its most likely place. Averaged over the unlabelled share, the scorer is 0.050-0.057 nDCG@10 higher than the hard route for all three rankers. It is within 0.005 of a score sum whose weights are tuned on the development queries (\cref{app:prob}).

The router is a tool for unlabelled imagery of regions that the labelled archive already covers. About 96\% of the gallery patches lie within 1\,km of a router-training patch, and when the training patches within 5\,km of the gallery are removed, the router still recovers 35-45\% of the gain of the country filter (\cref{app:router}). The linear router also scores higher than a training-free nearest-neighbour router over the same training patches for all three rankers (\cref{tab:router_withheld}), and it needs about 325 times less memory.

\paragraph{Free-form place names.} \oursbench{} queries write every place in one canonical form. To test other forms, we rewrite only the place phrase of the benchmark queries using public gazetteer data and character edits. The rewrites are alternate-language names, one- or two-character misspellings, demonyms, a city without its country, first-level regions, and ``the capital of X''. We drop rewritten queries that the deterministic parser of \cref{ssec:intent} (the released parser) already resolves exactly. This gives 13,923 test queries over the full corpus. All results use SigLIP2-(Ours) as ranker. On these queries, the released parser reaches 0.037 nDCG@10. Extended with the complete public gazetteer and fuzzy matching, it reaches 0.473 (0.418 with about 40\% of the gazetteer forms withheld), within 0.006 of an oracle route to the correct shard (0.479; \cref{app:freeform}).

\section{Limitations}
\label{sec:limitations}

\oursdata{} inherits the coverage of its POI source, which provides stronger supervision for urban, residential, and commercial scenes than for rural or sparsely populated regions. \oursbench{} is metadata-defined and transductive: its relevance labels derive from the same POI metadata as the captions, and most of its gallery also appears in the training split. A test collection with human relevance judgments, in which the non-relevant images come from the same place as the relevant ones, is the natural next step.

\section{Conclusion}
\label{sec:conclusion}

We presented \ours{}, a hierarchical retrieval framework that resolves place constraints before semantic ranking. With it we introduced \oursdata{}, a corpus of POI-grounded captions that name the city and country of every patch, and \oursbench{}, a diagnostic benchmark for place-constrained retrieval. Fine-tuned on \oursdata{}, a single SigLIP2-(Ours) checkpoint improves mean zero-shot classification accuracy on seven EO benchmarks by 3.49\,pp and mean recall on the RSICD and RSITMD retrieval benchmarks by 2.43\,pp over the pretrained SigLIP2. It also raises country top-1 accuracy by 29.4\,pp on scene-disjoint patches (\cref{app:geoprobe}). On \oursbench{}, a metadata-only lexical ranker reaches 0.626 nDCG@10 under the country+city filter, a reference that geo-aware EO benchmarks should report. For patches without place labels, a learned router predicts the place from the stored image embeddings and recovers 70-80\% of the country filter's gain over category-text ranking on a scene-disjoint gallery of covered regions (\cref{app:router}).

\clearpage
\bibliographystyle{assets/plainnat}
\bibliography{references}

\begin{thebibliography}{50}
\providecommand{\natexlab}[1]{#1}
\providecommand{\url}[1]{\texttt{#1}}
\expandafter\ifx\csname urlstyle\endcsname\relax
  \providecommand{\doi}[1]{doi: #1}\else
  \providecommand{\doi}{doi: \begingroup \urlstyle{rm}\Url}\fi

\bibitem[Ailuro et~al.(2026)Ailuro, Markov, Mahdi, Boychev, Van~Gool, and Paudel]{ailuro2026osmda}
Stefan~Maria Ailuro, Mario Markov, Mohammad Mahdi, Delyan Boychev, Luc Van~Gool, and Danda~Pani Paudel.
\newblock Osmda: Openstreetmap-based domain adaptation for remote sensing vlms.
\newblock \emph{arXiv preprint arXiv:2603.11804}, 2026.

\bibitem[Bourcier et~al.(2024)Bourcier, Dashyan, Alahari, and Chanussot]{bourcier2024learning}
Jules Bourcier, Gohar Dashyan, Karteek Alahari, and Jocelyn Chanussot.
\newblock Learning representations of satellite images from metadata supervision.
\newblock In \emph{European Conference on Computer Vision}, pages 54--71. Springer, 2024.

\bibitem[Cambrin et~al.(2025)Cambrin, Vaiani, Gallipoli, Cagliero, and Garza]{cambrin2025closp}
Daniele~Rege Cambrin, Lorenzo Vaiani, Giuseppe Gallipoli, Luca Cagliero, and Paolo Garza.
\newblock Closp: A unified semantic space for sar, msi, and text in remote sensing.
\newblock \emph{arXiv preprint arXiv:2507.10403}, 2025.

\bibitem[Chen et~al.(2024)Chen, Hou, Khan, and Khan]{chen2024progressive}
Shiming Chen, Wenjin Hou, Salman Khan, and Fahad~Shahbaz Khan.
\newblock Progressive semantic-guided vision transformer for zero-shot learning.
\newblock In \emph{Proceedings of the IEEE/CVF Conference on Computer Vision and Pattern Recognition (CVPR)}, pages 23964--23974, 2024.

\bibitem[Cheng et~al.(2017)Cheng, Han, and Lu]{cheng2017remote}
Gong Cheng, Junwei Han, and Xiaoqiang Lu.
\newblock Remote sensing image scene classification: Benchmark and state of the art.
\newblock \emph{Proceedings of the IEEE}, 105\penalty0 (10):\penalty0 1865--1883, 2017.

\bibitem[Christie et~al.(2018)Christie, Fendley, Wilson, and Mukherjee]{christie2018functional}
Gordon Christie, Neil Fendley, James Wilson, and Ryan Mukherjee.
\newblock Functional map of the world.
\newblock In \emph{2018 IEEE/CVF conference on computer vision and pattern recognition}, pages 6172--6180. IEEE, 2018.

\bibitem[Corley et~al.(2025)Corley, Nsutezo, Ortiz, Robinson, Dodhia, Ferres, and Najafirad]{corley2025flavars}
Isaac Corley, Simone~Fobi Nsutezo, Anthony Ortiz, Caleb Robinson, Rahul Dodhia, Juan M~Lavista Ferres, and Peyman Najafirad.
\newblock Flavars: A multimodal foundational language and vision alignment model for remote sensing.
\newblock \emph{arXiv preprint arXiv:2501.08490}, 2025.

\bibitem[Dhakal et~al.(2024)Dhakal, Ahmad, Khanal, Sastry, Kerner, and Jacobs]{dhakal2024sat2cap}
Aayush Dhakal, Adeel Ahmad, Subash Khanal, Srikumar Sastry, Hannah Kerner, and Nathan Jacobs.
\newblock Sat2cap: Mapping fine-grained textual descriptions from satellite images.
\newblock In \emph{2024 IEEE/CVF Conference on Computer Vision and Pattern Recognition Workshops (CVPRW)}, pages 533--542. IEEE, 2024.

\bibitem[Ding et~al.(2019)Ding, Zhang, Khan, Tang, Zhang, and Porikli]{ding2019feature}
Guodong Ding, Shanshan Zhang, Salman Khan, Zhenmin Tang, Jian Zhang, and Fatih Porikli.
\newblock Feature affinity-based pseudo labeling for semi-supervised person re-identification.
\newblock \emph{IEEE Transactions on Multimedia}, 21\penalty0 (11):\penalty0 2891--2902, 2019.

\bibitem[{Foursquare Labs, Inc.}(2024)]{foursquare2024osplaces}
{Foursquare Labs, Inc.}
\newblock {Foursquare Open Source Places (FSQ OS Places)}, 2024.
\newblock \url{https://opensource.foursquare.com/os-places/}.

\bibitem[Ge et~al.(2025)Ge, Zhang, Zheng, Guo, and Liang]{ge2025rsteller}
Junyao Ge, Xu~Zhang, Yang Zheng, Kaitai Guo, and Jimin Liang.
\newblock Rsteller: Scaling up visual language modeling in remote sensing with rich linguistic semantics from openly available data and large language models.
\newblock \emph{ISPRS Journal of Photogrammetry and Remote Sensing}, 226:\penalty0 146--163, 2025.

\bibitem[Gollapudi et~al.(2023)Gollapudi, Karia, Sivashankar, Krishnaswamy, Begwani, Raz, Lin, Zhang, Mahapatro, Srinivasan, et~al.]{gollapudi2023filtered}
Siddharth Gollapudi, Neel Karia, Varun Sivashankar, Ravishankar Krishnaswamy, Nikit Begwani, Swapnil Raz, Yiyong Lin, Yin Zhang, Neelam Mahapatro, Premkumar Srinivasan, et~al.
\newblock Filtered-diskann: Graph algorithms for approximate nearest neighbor search with filters.
\newblock In \emph{Proceedings of the ACM Web Conference 2023}, pages 3406--3416, 2023.

\bibitem[Hasan et~al.(2026)Hasan, Hossain, Roy, Bhowmik, Patel, Singha, Chaudhuri, Khan, and Banerjee]{hasan2026geomeld}
Maram Hasan, Md~Aminur Hossain, Savitra Roy, Souparna Bhowmik, Ayush~V Patel, Mainak Singha, Subhasis Chaudhuri, Muhammad~Haris Khan, and Biplab Banerjee.
\newblock Geomeld: Toward semantically grounded foundation models for remote sensing.
\newblock \emph{arXiv preprint arXiv:2604.10591}, 2026.

\bibitem[Helber et~al.(2019)Helber, Bischke, Dengel, and Borth]{helber2019eurosat}
Patrick Helber, Benjamin Bischke, Andreas Dengel, and Damian Borth.
\newblock Eurosat: A novel dataset and deep learning benchmark for land use and land cover classification.
\newblock \emph{IEEE Journal of Selected Topics in Applied Earth Observations and Remote Sensing}, 12\penalty0 (7):\penalty0 2217--2226, 2019.

\bibitem[Jia et~al.(2021)Jia, Yang, Xia, Chen, Parekh, Pham, Le, Sung, Li, and Duerig]{jia2021scaling}
Chao Jia, Yinfei Yang, Ye~Xia, Yi-Ting Chen, Zarana Parekh, Hieu Pham, Quoc Le, Yun-Hsuan Sung, Zhen Li, and Tom Duerig.
\newblock Scaling up visual and vision-language representation learning with noisy text supervision.
\newblock In \emph{International conference on machine learning}, pages 4904--4916. PMLR, 2021.

\bibitem[Klemmer et~al.(2025)Klemmer, Rolf, Robinson, Mackey, and Ru{\ss}wurm]{klemmer2025satclip}
Konstantin Klemmer, Esther Rolf, Caleb Robinson, Lester Mackey, and Marc Ru{\ss}wurm.
\newblock Satclip: Global, general-purpose location embeddings with satellite imagery.
\newblock In \emph{Proceedings of the AAAI Conference on Artificial Intelligence}, volume~39, pages 4347--4355, 2025.

\bibitem[Kuckreja et~al.(2024)Kuckreja, Danish, Naseer, Das, Khan, and Khan]{kuckreja2024geochat}
Kartik Kuckreja, Muhammad~Sohail Danish, Muzammal Naseer, Abhijit Das, Salman Khan, and Fahad~Shahbaz Khan.
\newblock Geochat: Grounded large vision-language model for remote sensing.
\newblock In \emph{2024 IEEE/CVF Conference on Computer Vision and Pattern Recognition (CVPR)}, pages 27831--27840. IEEE, 2024.

\bibitem[Ladhar(2025)]{gajeshladhar_corefive_2025}
Gajesh Ladhar.
\newblock core-five: A multi-modal geospatial dataset for foundation models.
\newblock Hugging Face Datasets, \url{https://huggingface.co/datasets/gajeshladhar/core-five}, 2025.

\bibitem[Li et~al.(2017)Li, Dou, Tao, Hou, Chen, Peng, Deng, and Zhao]{li2017rsi}
Haifeng Li, Xin Dou, Chao Tao, Zhixiang Hou, Jie Chen, Jian Peng, Min Deng, and Ling Zhao.
\newblock Rsi-cb: A large scale remote sensing image classification benchmark via crowdsource data.
\newblock \emph{arXiv preprint arXiv:1705.10450}, 2017.

\bibitem[Li et~al.(2025{\natexlab{a}})Li, Cao, Liu, Wang, Jiang, Wang, and Meng]{li2025annotation}
Kaiyu Li, Xiangyong Cao, Ruixun Liu, Shihong Wang, Zixuan Jiang, Zhi Wang, and Deyu Meng.
\newblock Annotation-free open-vocabulary segmentation for remote-sensing images.
\newblock \emph{arXiv preprint arXiv:2508.18067}, 2025{\natexlab{a}}.

\bibitem[Li et~al.(2024)Li, Ding, and Elhoseiny]{li2024vrsbench}
Xiang Li, Jian Ding, and Mohamed Elhoseiny.
\newblock Vrsbench: A versatile vision-language benchmark dataset for remote sensing image understanding.
\newblock \emph{Advances in Neural Information Processing Systems}, 37:\penalty0 3229--3242, 2024.

\bibitem[Li et~al.(2025{\natexlab{b}})Li, Yu, Muhtar, Zhang, Xiao, Ghamisi, and Zhu]{li2025farslip}
Zhenshi Li, Weikang Yu, Dilxat Muhtar, Xueliang Zhang, Pengfeng Xiao, Pedram Ghamisi, and Xiao~Xiang Zhu.
\newblock Farslip: Discovering effective clip adaptation for fine-grained remote sensing understanding.
\newblock \emph{arXiv preprint arXiv:2511.14901}, 2025{\natexlab{b}}.

\bibitem[Liang et~al.(2026)Liang, Xiao, Hu, Ke, Wang, Xiong, Jiang, and Wang]{liang2026geopriorclip}
Aokun Liang, Xi~Xiao, Xiangyun Hu, Tao Ke, Tianyang Wang, Yibing Xiong, Huiwei Jiang, and Xiao Wang.
\newblock Geopriorclip: a foundational remote sensing vision-language model enhanced with cascaded geographic information priors.
\newblock \emph{Geo-spatial Information Science}, pages 1--24, 2026.

\bibitem[Liu et~al.(2025)Liu, Chen, Zhao, Zou, and Shi]{liu2025text2earth}
Chenyang Liu, Keyan Chen, Rui Zhao, Zhengxia Zou, and Zhenwei Shi.
\newblock Text2earth: Unlocking text-driven remote sensing image generation with a global-scale dataset and a foundation model.
\newblock \emph{IEEE Geoscience and Remote Sensing Magazine}, 13\penalty0 (3):\penalty0 238--259, 2025.

\bibitem[Liu et~al.(2024)Liu, Chen, Guan, Zhou, Zhu, Ye, Fu, and Zhou]{liu2024remoteclip}
Fan Liu, Delong Chen, Zhangqingyun Guan, Xiaocong Zhou, Jiale Zhu, Qiaolin Ye, Liyong Fu, and Jun Zhou.
\newblock Remoteclip: A vision language foundation model for remote sensing.
\newblock \emph{IEEE Transactions on Geoscience and Remote Sensing}, 62:\penalty0 1--16, 2024.

\bibitem[Long et~al.(2021)Long, Xia, Li, Yang, Yang, Zhu, Zhang, and Li]{long2021creating}
Yang Long, Gui-Song Xia, Shengyang Li, Wen Yang, Michael~Ying Yang, Xiao~Xiang Zhu, Liangpei Zhang, and Deren Li.
\newblock On creating benchmark dataset for aerial image interpretation: Reviews, guidances, and million-aid.
\newblock \emph{IEEE Journal of selected topics in applied earth observations and remote sensing}, 14:\penalty0 4205--4230, 2021.

\bibitem[Lu et~al.(2017)Lu, Wang, Zheng, and Li]{lu2017exploring}
Xiaoqiang Lu, Binqiang Wang, Xiangtao Zheng, and Xuelong Li.
\newblock Exploring models and data for remote sensing image caption generation.
\newblock \emph{IEEE Transactions on Geoscience and Remote Sensing}, 56\penalty0 (4):\penalty0 2183--2195, 2017.

\bibitem[Mai et~al.(2023)Mai, Lao, He, Song, and Ermon]{mai2023csp}
Gengchen Mai, Ni~Lao, Yutong He, Jiaming Song, and Stefano Ermon.
\newblock Csp: Self-supervised contrastive spatial pre-training for geospatial-visual representations.
\newblock In \emph{International Conference on Machine Learning}, pages 23498--23515. PMLR, 2023.

\bibitem[Mall et~al.(2024)Mall, Phoo, Liu, Vondrick, Hariharan, and Bala]{mall2024remote}
Utkarsh~Kumar Mall, Cheng~Perng Phoo, Meilin Liu, Carl Vondrick, Bharath Hariharan, and Kavita Bala.
\newblock Remote sensing vision-language foundation models without annotations via ground remote alignment.
\newblock In \emph{International Conference on Learning Representations}, volume 2024, pages 49294--49314, 2024.

\bibitem[Marimo et~al.(2025)Marimo, Blumenstiel, Nitsche, Jakubik, and Brunschwiler]{marimo2025beyond}
Clive~Tinashe Marimo, Benedikt Blumenstiel, Maximilian Nitsche, Johannes Jakubik, and Thomas Brunschwiler.
\newblock Beyond the visible: Multispectral vision-language learning for earth observation.
\newblock In \emph{Joint European Conference on Machine Learning and Knowledge Discovery in Databases}, pages 359--375. Springer, 2025.

\bibitem[Muhtar et~al.(2024)Muhtar, Li, Gu, Zhang, and Xiao]{muhtar2024lhrs}
Dilxat Muhtar, Zhenshi Li, Feng Gu, Xueliang Zhang, and Pengfeng Xiao.
\newblock Lhrs-bot: Empowering remote sensing with vgi-enhanced large multimodal language model.
\newblock In \emph{European Conference on Computer Vision}, pages 440--457. Springer, 2024.

\bibitem[Patel et~al.(2024)Patel, Kraft, Guestrin, and Zaharia]{patel2024acorn}
Liana Patel, Peter Kraft, Carlos Guestrin, and Matei Zaharia.
\newblock Acorn: Performant and predicate-agnostic search over vector embeddings and structured data.
\newblock \emph{Proceedings of the ACM on Management of Data}, 2\penalty0 (3):\penalty0 1--27, 2024.

\bibitem[Radford et~al.(2021)Radford, Kim, Hallacy, Ramesh, Goh, Agarwal, Sastry, Askell, Mishkin, Clark, Krueger, and Sutskever]{radford2021learningtransferablevisualmodels}
Alec Radford, Jong~Wook Kim, Chris Hallacy, Aditya Ramesh, Gabriel Goh, Sandhini Agarwal, Girish Sastry, Amanda Askell, Pamela Mishkin, Jack Clark, Gretchen Krueger, and Ilya Sutskever.
\newblock Learning transferable visual models from natural language supervision, 2021.
\newblock \url{https://arxiv.org/abs/2103.00020}.

\bibitem[Silva et~al.(2024)Silva, Magalh{\~a}es, Tuia, and Martins]{silva2024large}
Jo{\~a}o~Daniel Silva, Jo{\~a}o Magalh{\~a}es, Devis Tuia, and Bruno Martins.
\newblock Large language models for captioning and retrieving remote sensing images.
\newblock \emph{arXiv preprint arXiv:2402.06475}, 2024.

\bibitem[Tschannen et~al.(2025)Tschannen, Gritsenko, Wang, Naeem, Alabdulmohsin, Parthasarathy, Evans, Beyer, Xia, Mustafa, et~al.]{tschannen2025siglip}
Michael Tschannen, Alexey Gritsenko, Xiao Wang, Muhammad~Ferjad Naeem, Ibrahim Alabdulmohsin, Nikhil Parthasarathy, Talfan Evans, Lucas Beyer, Ye~Xia, Basil Mustafa, et~al.
\newblock Siglip 2: Multilingual vision-language encoders with improved semantic understanding, localization, and dense features.
\newblock \emph{arXiv preprint arXiv:2502.14786}, 2025.

\bibitem[Vivanco~Cepeda et~al.(2023)Vivanco~Cepeda, Nayak, and Shah]{vivanco2023geoclip}
Vicente Vivanco~Cepeda, Gaurav~Kumar Nayak, and Mubarak Shah.
\newblock Geoclip: Clip-inspired alignment between locations and images for effective worldwide geo-localization.
\newblock \emph{Advances in Neural Information Processing Systems}, 36:\penalty0 8690--8701, 2023.

\bibitem[Wang et~al.(2024)Wang, Prabha, Huang, Wu, and Rajagopal]{wang2024skyscript}
Zhecheng Wang, Rajanie Prabha, Tianyuan Huang, Jiajun Wu, and Ram Rajagopal.
\newblock Skyscript: A large and semantically diverse vision-language dataset for remote sensing.
\newblock In \emph{Proceedings of the AAAI conference on artificial intelligence}, volume~38, pages 5805--5813, 2024.

\bibitem[Xia et~al.(2017)Xia, Hu, Hu, Shi, Bai, Zhong, Zhang, and Lu]{xia2017aid}
Gui-Song Xia, Jingwen Hu, Fan Hu, Baoguang Shi, Xiang Bai, Yanfei Zhong, Liangpei Zhang, and Xiaoqiang Lu.
\newblock Aid: A benchmark data set for performance evaluation of aerial scene classification.
\newblock \emph{IEEE transactions on geoscience and remote sensing}, 55\penalty0 (7):\penalty0 3965--3981, 2017.

\bibitem[Xiong et~al.(2025)Xiong, Wang, Yu, Stewart, Zhao, Lehmann, Dujardin, Yuan, Ghamisi, and Zhu]{xiong2025dofa}
Zhitong Xiong, Yi~Wang, Weikang Yu, Adam~J Stewart, Jie Zhao, Nils Lehmann, Thomas Dujardin, Zhenghang Yuan, Pedram Ghamisi, and Xiao~Xiang Zhu.
\newblock Dofa-clip: Multimodal vision-language foundation models for earth observation.
\newblock \emph{arXiv preprint arXiv:2503.06312}, 2025.

\bibitem[Yuan et~al.(2024)Yuan, Xiong, Mou, and Zhu]{yuan2024chatearthnet}
Zhenghang Yuan, Zhitong Xiong, Lichao Mou, and Xiao~Xiang Zhu.
\newblock Chatearthnet: A global-scale image-text dataset empowering vision-language geo-foundation models.
\newblock \emph{Earth System Science Data Discussions}, 2024:\penalty0 1--24, 2024.

\bibitem[Yuan et~al.(2022)Yuan, Zhang, Fu, Li, Deng, Wang, and Sun]{yuan2022exploring}
Zhiqiang Yuan, Wenkai Zhang, Kun Fu, Xuan Li, Chubo Deng, Hongqi Wang, and Xian Sun.
\newblock Exploring a fine-grained multiscale method for cross-modal remote sensing image retrieval.
\newblock \emph{arXiv preprint arXiv:2204.09868}, 2022.

\bibitem[Zavras et~al.(2026)Zavras, Michail, Zhu, Demir, and Papoutsis]{zavras2026gaia}
Angelos Zavras, Dimitrios Michail, Xiao~Xiang Zhu, Beg{\"u}m Demir, and Ioannis Papoutsis.
\newblock Gaia: A global, multimodal, multiscale vision--language dataset for remote sensing image analysis.
\newblock \emph{IEEE Geoscience and Remote Sensing Magazine}, 2026.

\bibitem[Zhai et~al.(2023)Zhai, Mustafa, Kolesnikov, and Beyer]{zhai2023sigmoid}
Xiaohua Zhai, Basil Mustafa, Alexander Kolesnikov, and Lucas Beyer.
\newblock Sigmoid loss for language image pre-training.
\newblock In \emph{2023 IEEE/CVF International Conference on Computer Vision (ICCV)}, pages 11941--11952. IEEE, 2023.

\bibitem[Zhang et~al.(2024)Zhang, Zhao, Guo, and Yin]{zhang2024rs5m}
Zilun Zhang, Tiancheng Zhao, Yulong Guo, and Jianwei Yin.
\newblock Rs5m and georsclip: A large-scale vision-language dataset and a large vision-language model for remote sensing.
\newblock \emph{IEEE Transactions on Geoscience and Remote Sensing}, 62:\penalty0 1--23, 2024.

\bibitem[Zhao et~al.(2025)Zhao, Zhang, Yang, Zhang, Kang, and Gong]{zhao2025luojiahog}
Yuanxin Zhao, Mi~Zhang, Bingnan Yang, Zhan Zhang, Jujia Kang, and Jianya Gong.
\newblock Luojiahog: A hierarchy oriented geo-aware image caption dataset for remote sensing image--text retrieval.
\newblock \emph{ISPRS Journal of Photogrammetry and Remote Sensing}, 222:\penalty0 130--151, 2025.

\bibitem[Zhong et~al.(2024)Zhong, Hao, Yan, Zhang, Song, and Liang]{zhong2024urbancross}
Siru Zhong, Xixuan Hao, Yibo Yan, Ying Zhang, Yangqiu Song, and Yuxuan Liang.
\newblock Urbancross: Enhancing satellite image-text retrieval with cross-domain adaptation.
\newblock In \emph{Proceedings of the 32nd ACM International Conference on Multimedia}, pages 6307--6315, 2024.

\bibitem[Zhou et~al.(2018)Zhou, Newsam, Li, and Shao]{zhou2018patternnet}
Weixun Zhou, Shawn Newsam, Congmin Li, and Zhenfeng Shao.
\newblock Patternnet: A benchmark dataset for performance evaluation of remote sensing image retrieval.
\newblock \emph{ISPRS journal of photogrammetry and remote sensing}, 145:\penalty0 197--209, 2018.

\bibitem[Zhou et~al.(2026)Zhou, Zhong, Feng, Zhang, Jiang, Yan, and Yang]{zhou2026towards}
Yue Zhou, Zhihang Zhong, Litong Feng, Wayne Zhang, Xue Jiang, Junchi Yan, and Xue Yang.
\newblock Towards vision-language geo-foundation models: A survey.
\newblock \emph{The Photogrammetric Record}, 41\penalty0 (196):\penalty0 e70066, 2026.

\bibitem[Zhu et~al.(2025{\natexlab{a}})Zhu, Wang, Chen, Liu, Ye, Gu, Tian, Duan, Su, Shao, et~al.]{zhu2025internvl3}
Jinguo Zhu, Weiyun Wang, Zhe Chen, Zhaoyang Liu, Shenglong Ye, Lixin Gu, Hao Tian, Yuchen Duan, Weijie Su, Jie Shao, et~al.
\newblock Internvl3: Exploring advanced training and test-time recipes for open-source multimodal models.
\newblock \emph{arXiv preprint arXiv:2504.10479}, 2025{\natexlab{a}}.

\bibitem[Zhu et~al.(2025{\natexlab{b}})Zhu, Lao, Ji, Luo, Wu, Zhang, Ru, Wang, Chen, Yang, et~al.]{zhu2025skysense}
Qi~Zhu, Jiangwei Lao, Deyi Ji, Junwei Luo, Kang Wu, Yingying Zhang, Lixiang Ru, Jian Wang, Jingdong Chen, Ming Yang, et~al.
\newblock Skysense-o: Towards open-world remote sensing interpretation with vision-centric visual-language modeling.
\newblock In \emph{2025 IEEE/CVF Conference on Computer Vision and Pattern Recognition (CVPR)}, pages 14733--14744. IEEE, 2025{\natexlab{b}}.

\end{thebibliography}

\clearpage
\beginappendix
\section{Intent Decoding and Location Resolution}
\label{supp:intent}
\label{app:routing}

The deterministic parser matches country names and unambiguous aliases (\eg, ``U.S.'', ``USA'', ``UK'', ``UAE'') against a gazetteer of the 197 benchmark countries and all corpus countries, taking the longest match on word boundaries. Names are matched case-insensitively and upper-case acronyms case-sensitively, so the pronoun ``us'' is never read as a country. A city of the parsed country is matched in the same way, but only when it ends the place phrase (followed by a comma, the country, or the end of the query). A query in which a known city name is only part of a longer unknown one, such as ``Porto'' in ``Porto Alegre'', therefore falls back to the country shard rather than selecting a wrong city.

On \oursbench{}, the parser extracts the country of all 2,129 country-stage queries. Of these, 714 name one of 67 countries absent from the corpus, and the parser sends all of them to global search (\cref{supp:benchmark}). In contrast, an embedding-based matcher that selects the country with the nearest name sends 631 of these 714 queries to an unrelated country. We also tested 24 probe queries. Five of them state an explicit country and were routed correctly. The other 19 name a continent (``South America''), a cultural style (``Asian-style garden''), only a subnational place without its country (``Texas'', ``Paris''), or no place, and all 19 correctly triggered global search.

\subsection{Free-Form Place Names}
\label{app:freeform}

The benchmark queries write each place in one canonical form. To test other surface forms, we rewrite only the place phrase of the 4,454 queries with positives and keep the category and the relevant patches unchanged. The rewriting rules use public gazetteer data: GeoNames alternate names, first-level regions and capitals, and a public demonym list. We leave out rewritten queries that the deterministic parser described above, hereafter the released parser, already resolves exactly. The queries are split into a development half, used to choose all options and thresholds, and a test half, on which all numbers are reported.
The test half has 13,923 queries. Of these, 6,894 use an alternate-language name of the country or city, 3,844 contain a one- or two-character misspelling, and 579 use a demonym (``\textit{Turkish residential area}''). A further 1,558 name a city without its country, 957 name the first-level region of the city, and 91 have the form ``the capital of X''. In addition, 7,862 test queries name a country absent from the corpus or no place, and their correct route is global search.

We compare the released parser with an extended parser and a learned resolver. The extended parser keeps the released parser and adds the gazetteer's alternate names of countries and cities, demonyms, region names, and capitals. It also looks up a city named without its country when the name is unique among the corpus cities, and it applies edit-distance matching that abstains on ties and on ordinary English words. A second version of the extended parser withholds about 40\% of the alternate names, demonyms, regions, and capitals from its gazetteer, so that some of the test queries use a form it has never seen. The learned resolver used here is an MLP with a country head and a city head, and it is separate from the linear country resolver of \cref{ssec:country}. It takes as input the frozen text embedding of the query from the ranker's own text encoder, and it is trained on 128,330 synthetic queries that contain no withheld form and no test misspelling.

\begin{table}[h]
\centering
\small
\setlength{\tabcolsep}{5pt}
\begin{tabular}{@{}lccc@{}}
\toprule
 & \multicolumn{2}{c}{\textbf{nDCG@10}} & \textbf{False} \\
\cmidrule(lr){2-3}
\textbf{Location resolution} & \textbf{SigLIP2-(Ours)} & \textbf{Three rankers} & \textbf{routes (\%)} \\
\midrule
Global search (no resolution) & 0.002 & 0.002 & 0.0 \\
Released parser & 0.037 & 0.034-0.038 & 0.4 \\
\hl Extended parser, complete gazetteer & 0.473 & 0.419-0.473 & 0.2 \\
Extended parser, part of the gazetteer withheld & 0.418 & 0.372-0.418 & 0.8 \\
\quad + learned resolver as fallback & 0.454 & 0.398-0.454 & 1.7 \\
Learned resolver in place of the gazetteer & 0.415 & 0.360-0.415 & 5.8 \\
\midrule
Oracle route & 0.479 & 0.425-0.479 & 0.0 \\
\bottomrule
\end{tabular}
\caption{\textbf{Free-form place names.} Each row is one way of resolving the place named in the query, after which the category text is ranked inside the selected shard. Results are for the 13,923 test queries over the full corpus of 464,553 patches. \emph{Three rankers}: the range over the pretrained SigLIP, the pretrained SigLIP2, and SigLIP2-(Ours). \emph{False routes}: the share of the 7,862 test queries that should go to global search but are sent to a shard, measured with the SigLIP2-(Ours) text encoder for the learned resolver.}
\label{tab:freeform}
\end{table}

\Cref{tab:freeform} compares these resolvers by nDCG@10. The released parser sends all of these queries either to global search or to the country shard in place of the city shard. The extended parser with the complete gazetteer comes within 0.006 of the oracle route. Adding the learned resolver as a fallback behind this parser raises the score by 0.001 $[0.001, 0.002]$, and by 0.036 $[0.033, 0.038]$ when part of the gazetteer is withheld (paired bootstrap over queries). The learned resolver can also be used in place of the gazetteer, with its city head refining the country routes of the released parser. In this setting, it is level with the extended parser with part of the gazetteer withheld ($-0.003$ $[-0.007, 0.001]$) and 0.057 $[0.054, 0.061]$ below the extended parser with the complete gazetteer. It also sends 5.8\% of the queries that should go to global search to a shard (false routes), compared with 0.8\% and 0.2\% for the two extended parsers. The order of the rows is the same for all three rankers. Location resolution therefore stays deterministic, and the gazetteer-extended parser is included in the released code as an option.

\section{Caption Generation Prompt}
\label{supp:pipeline}
\label{supp:prompt}
\label{app:prompt}

The captioning model received each patch with the prompt below and wrote one caption per patch. The fields in braces were filled from the Foursquare records of all POIs that fall inside the patch.

\begin{promptbox}{Reference captioning prompt}
System: You are a satellite image captioning assistant. Write a single factual caption for the provided satellite image. Follow this format exactly: a satellite image of [CATEGORY] with [ATTRIBUTES] in [LOCATION]. Rules: (1) CATEGORY is the primary scene type. (2) ATTRIBUTES is a comma-separated list of 2-4 physical properties that are clearly visible in the image; use concise noun phrases. (3) LOCATION is the city and country from the provided metadata; do not invent or guess locations. (4) Do not mention POI names or street names. (5) The total caption must not exceed 20 words.\\[3pt]
User: POI name: \{poi\_name\}. Foursquare category: \{fsq\_category\}. Country: \{country\}. Locality: \{locality\}. Write the caption:
\end{promptbox}

\section{\oursbench{} Construction and Evaluation Protocol}
\label{supp:benchmark}

\paragraph{Query construction.} The queries are templated sentences, each built from a (place, category) pair, for example ``\textit{Industrial in Dominica}'' at the country stage. The country-stage queries name 197 countries, 130 of which are in the 140-country corpus. The 714 queries that name one of the other 67 countries test abstention. Specialized-stage queries are derived from 74 fine-grained source labels such as \textit{red roof} or \textit{cluster of buildings}. Their displayed text collapses these labels into nine generic categories, while relevance follows the fine-grained grouping.

\paragraph{Relevance and candidate corpus.} Category groups merge semantically related source labels (\eg, cropland, farm, and rice paddy). Relevance is derived from the geographic and category metadata of \oursdata{}, which makes it scalable across 140 countries. The criterion is category-level rather than instance-level. About 90\% of the full corpus (419,554 patches) also appears in the training split of our fine-tuned models (\cref{ssec:exp_geo}). \Cref{app:scenedisjoint} therefore repeats the evaluation on a scene-disjoint gallery, which contains only patches from scenes with no patch in the training split.

\paragraph{Relationship to existing EO retrieval benchmarks.} RSICD~\cite{lu2017exploring} and RSITMD~\cite{yuan2022exploring} are closed-set benchmarks. Success means recovering the one image that a human-written caption describes, among the 1,093 (RSICD) or 452 (RSITMD) test images, and no query states a place. \oursbench{} is instead an open-corpus task. Every patch of the queried category in the queried place counts as relevant, out of all 464,553 patches, and every query names a country.

\subsection{Evaluation Metrics}
\label{supp:metrics}
\label{app:metrics}

For a query $q$ with relevant set $R_q$, we report six metrics at cut-off $k$: nDCG@$k$, mAP@$k$, Recall@$k$, Success@$k$, P@$k$, and MRR@$k$. Success@$k$ is 1 if at least one of the top $k$ results is relevant. P@$k$ is the fraction of the returned top-$k$ list that is relevant. MRR@$k$ is the reciprocal rank of the first relevant item, or 0 if none of the top $k$ is relevant. All metrics are averaged over the 4,454 queries with positives ($|R_q|>0$). The ideal list of nDCG@$k$ contains $\min(|R_q|,k)$ relevant items. For mAP@$k$, we sum the precision at each relevant rank $i\le k$ and divide by $\min(|R_q|,k)$, so that it lies in $[0,1]$. Because many queries have hundreds of relevant patches, Recall@10 is necessarily small.

\section{Additional Dataset and Benchmark Statistics}
\label{supp:stats}

This section adds details on the categories, the geographic coverage, the captions, and the benchmark queries. The captioning model writes the category of each caption from the Foursquare category of the patch's POIs, which is mapped to one of the coarse categories of \cref{tab:stats}. Africa, Europe, and Oceania together contribute 15.8\% of the patches, and the patches outside the ten most frequent countries are spread across 130 countries (\cref{fig:coverage}). The models were trained on the released captions of the 419,554 training patches (3,798 word types after prefix removal). The number of relevant patches per \oursbench{} query varies widely across places (\cref{tab:bench_stats}); its effect on the scores is analysed in \cref{app:shardsize}.

\section{Training Details}
\label{supp:training}
\label{app:training}

\Cref{tab:train_config} lists the configuration of the two fine-tuned models. Both are trained on the \oursdata{} training split with the same protocol and differ only in the initial checkpoint, its native input resolution, and the form of the loss. Each model uses a single checkpoint for all reported tasks, the one after epoch 3. For SigLIP2, the gain on external classification is stable across the evaluated epochs. The seven-benchmark mean is 62.41\% at epoch 2 and 61.96\% at the selected epoch 3, against 58.47\% for the pretrained SigLIP2.

\begin{table}[H]
\centering
\small
\setlength{\tabcolsep}{5pt}
\begin{tabular}{@{}lcc@{}}
\toprule
 & \textbf{CLIP-(Ours)} & \textbf{SigLIP2-(Ours)} \\
\midrule
Initialisation$^{\ast}$ & CLIP ViT-L/14 & SigLIP2-L/16 \\
Input resolution & 224 & 512 \\
Pairs (\oursdata{}) & 419,554 & 419,554 \\
\oursdata caption text & full & full \\
Loss & softmax & sigmoid \\
Positive grouping in loss & scene & scene \\
Learning rate / weight decay & $5{\times}10^{-6}$ / 0.05 & $5{\times}10^{-6}$ / 0.05 \\
Per-GPU batch $\times$ accumulation & $128{\times}2$ & $128{\times}2$ \\
Epochs run / selected & 4 / 3 & 4 / 3 \\
\bottomrule
\end{tabular}
\caption{\textbf{Fine-tuning configuration.} Each column is one fine-tuned model and each row one setting. All runs use AdamW ($\beta{=}(0.9,0.98)$, $\epsilon{=}10^{-8}$), cosine decay with 5\% warm-up, bfloat16, and a multi-positive contrastive loss. One epoch is 410 optimiser steps of 256 pairs each. The validation split is scene-disjoint from the training split. $^{\ast}$Hugging Face checkpoints \texttt{openai/clip-vit-large-patch14} and \texttt{google/siglip2-large-patch16-512}.}
\label{tab:train_config}
\end{table}

\paragraph{Objective.} For a batch of image-caption pairs, every image is scored against every caption with the model's scaled cosine similarity, plus a learned bias for SigLIP2. For SigLIP2, each of these image-caption combinations is then trained with a binary (sigmoid) cross-entropy~\cite{zhai2023sigmoid}. For CLIP, we keep its softmax contrastive loss~\cite{radford2021learningtransferablevisualmodels} and average the log-likelihood over all positive captions of an image, and symmetrically over all positive images of a caption. Unlike InfoNCE, which has a single positive per image, both losses allow several captions in a batch to be positives for the same image. The positives are all captions of the same source scene, for both models. This matters for \oursdata{}, where neighbouring patches of one scene often share a category and a place.

\section{Qualitative Caption Comparison}
\label{supp:qual}

We compare our captions side by side with two alternatives on three geographically diverse patches (\cref{tab:qualitative}). \textbf{Classification-only} captions append the patch's category to the template ``\textit{a satellite image of}'' and carry no attribute or place information. \textbf{GPT-4o} captions were generated by GPT-4o from the image and its place. They are verbose and introduce unverifiable measurements (lane widths, tree-crown diameters, building footprints). \textbf{Our captions} are the released \oursdata{} captions, which are short and take the place from the metadata. As the second row shows, their category follows the POI record: \textit{Water} reflects the mapped POI rather than the dominant visible content.

\begin{table}[h]
\centering
\scriptsize
\renewcommand{\arraystretch}{1.3}
\setlength{\tabcolsep}{3pt}
\begin{tabular}{@{}>{\centering\arraybackslash}m{1.55cm}>{\raggedright\arraybackslash}m{2.0cm}>{\raggedright\arraybackslash}m{6.3cm}>{\raggedright\arraybackslash}m{3.3cm}@{}}
\toprule
\textbf{Image} & \textbf{Classification} & \textbf{GPT-4o (first three sentences)} & \textbf{Ours (released)} \\
\midrule
\includegraphics[width=1.45cm,valign=m]{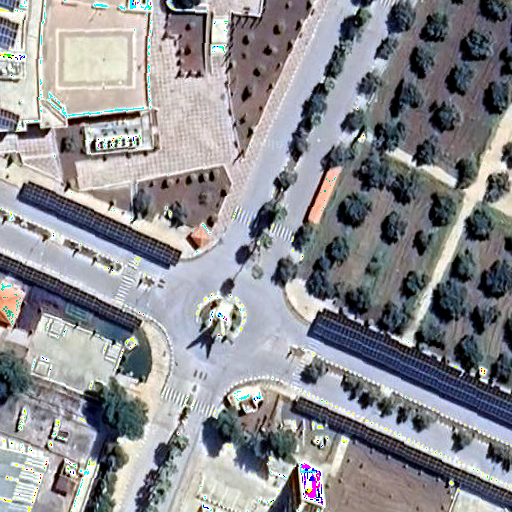}
& a satellite image of Park
& Irbid, Jordan features a university campus with several academic buildings visible in the top-left quadrant. A roundabout is centrally located, connecting multiple roads with lane widths of approximately 3.5 meters. An organized grove of trees occupies the right side, with individual tree crowns measuring about 4 meters in diameter.
& a satellite image of Park with roundabout and intersection in Irbid, Jordan. \\
\midrule
\includegraphics[width=1.45cm,valign=m]{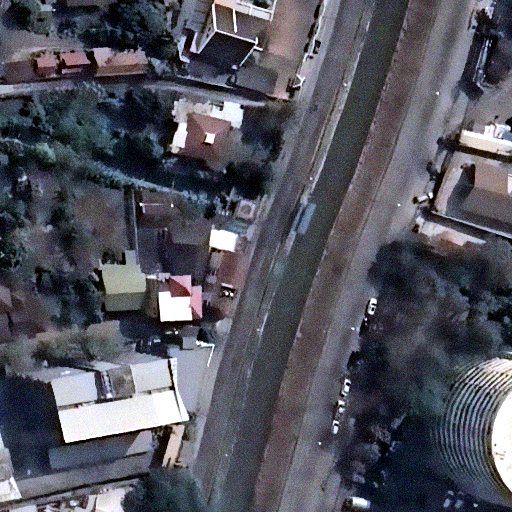}
& a satellite image of Water
& Su Thep, Chiang Mai, Thailand. A canal runs vertically through the center, flanked by a road with lanes approximately 3.5 m wide. Residential buildings with varied footprints, averaging $\approx$150 m$^2$, are clustered along the left side of the canal.
& a satellite image of Water with water tower and urban area in Chiang Mai, Thailand. \\
\midrule
\includegraphics[width=1.45cm,valign=m]{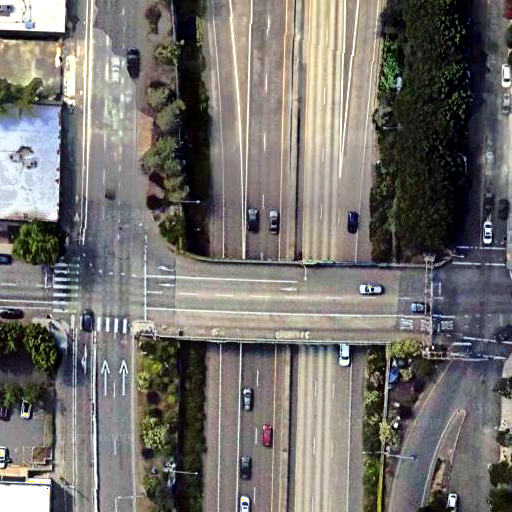}
& a satellite image of Commercial
& Portland, Oregon, United States. A major highway runs vertically through the center, featuring multiple lanes with an approximate width of 3.5 m each. An intersection is visible at the bottom-left, with marked crosswalks and traffic signals.
& a satellite image of Commercial with multi-lane overpass in Portland, United States. \\
\bottomrule
\end{tabular}
\caption{\textbf{Qualitative comparison of captioning approaches.} In our captions, the place is taken from the metadata, the category is written from the Foursquare category, and the attributes are generated. Imagery via Core-Five.}
\label{tab:qualitative}
\end{table}

\section{Additional Place-Constrained Retrieval Analyses}
\label{app:efficiency}

\Cref{tab:geo_deltas} reports the effect of fine-tuning on nDCG@10 under country+city routing, with 95\% paired bootstrap intervals over queries.

\begin{table}[H]
\centering
\footnotesize
\setlength{\tabcolsep}{4pt}
\begin{tabular}{@{}lcccc@{}}
\toprule
\textbf{Fine-tuned vs.\ pretrained} & \textbf{Overall} & \textbf{Country} & \textbf{City} & \textbf{Specialized} \\
\midrule
CLIP ViT-L/14 & \textbf{+0.034} [0.030, 0.039] & \textbf{+0.058} [0.049, 0.068] & \textbf{+0.040} [0.032, 0.047] & +0.004 [$-$0.001, 0.010] \\
SigLIP2-L/16 & \textbf{+0.015} [0.011, 0.019] & \textbf{+0.027} [0.018, 0.035] & \textbf{+0.014} [0.007, 0.020] & \textbf{+0.006} [0.001, 0.012] \\
\bottomrule
\end{tabular}
\caption{\textbf{Effect of fine-tuning on \oursbench.} Each entry is the change in nDCG@10 from the pretrained to the fine-tuned model under country+city routing, with its 95\% paired bootstrap interval. Columns give the overall result and the three benchmark stages. Bold marks changes whose intervals exclude zero at the printed precision.}
\label{tab:geo_deltas}
\end{table}

\paragraph{Efficiency.} We measure search time with the released code on one RTX A6000, using pre-computed image and query embeddings in half precision and excluding text encoding. A global brute-force search over 464,553 patches takes a median of 1.2-1.5\,ms per query, depending on embedding width. For the 4,454 queries with positives, country+city routing reduces the median candidate set to 284 patches (95th percentile 5,727) and the median time to about 0.3\,ms.

\section{Train-Test Overlap Check for External Benchmarks}
\label{app:overlap}

We checked all 419,554 unique training images against the 151,918 images of the nine external evaluation sets (AID, EuroSAT, FMoW, MillionAID, NWPU-RESISC45, PatternNet, RSI-CB256, RSICD, RSITMD) and found no shared paths, file names, or file contents. We then ran a perceptual search with 64-bit pHash nearest neighbours, dHash confirmation, full views, and six 80\% crops. This search produced 18 candidate pairs, mostly featureless sea patches. All 18 were rejected after an aligned pixel comparison with SSIM, correlation, edge, and error thresholds, which leaves no confirmed or probable duplicate. The check covers direct reuse, re-encoding, resizing, and the tested crops.

\section{Further Diagnostics}
\label{app:diagnostics}

This section reports analyses that test the robustness of the conclusions of \cref{sec:experiments}. Apart from the caption ablation of \cref{app:ablation}, none of them involves additional training of the vision-language models.

\subsection{Text Padding and Lower-Casing}
\label{app:padding}

SigLIP and SigLIP2 are sensitive to how the query text is prepared. Both are trained with text padded to a fixed length of 64 tokens. SigLIP2 is also trained on lower-cased text, which its documentation asks users to reproduce. All results for these two families use this padding, and all SigLIP2 results use lower-cased text, as in our training code. Without the 64-token padding, nDCG@10 under country+city routing falls to the level of a random order within the shard for both families (0.281-0.283 against 0.282). The released code applies both settings automatically according to the model family. The CLIP and SigLIP tokenisers lower-case text internally.

\subsection{Outcomes for All 23,470 Queries}
\label{app:allqueries}

\Cref{tab:allqueries} shows what the deterministic parser does with every query, including the 19,016 without positives. For 18,080 of these (95.1\%), the missing item is the place itself. For 18,073 of them, the parser output identifies this case without any model, because the route records that the named country is absent or that the query fell back from a city to its country. The other seven are the queries for ``Al Khobar, Saudi Arabia'', which are sent to the corpus city ``Khobar''. The remaining 936 queries name a place that is in the corpus but has no patch of the requested category.

\begin{table}[h]
\centering
\small
\setlength{\tabcolsep}{5pt}
\begin{tabular}{@{}lrrrr@{}}
\toprule
 & \textbf{Country} & \textbf{City} & \textbf{Specialized} & \textbf{All} \\
\midrule
Queries & 2,129 & 19,502 & 1,839 & 23,470 \\
\midrule
\multicolumn{5}{@{}l}{\textit{Location resolution (correct / applicable)}} \\
Named country in corpus $\rightarrow$ that country & 1,415 / 1,415 & 16,481 / 16,481 & 1,839 / 1,839 & 19,735 / 19,735 \\
Named country absent $\rightarrow$ global search & 714 / 714 & 3,021 / 3,021 & - & 3,735 / 3,735 \\
Named city in corpus $\rightarrow$ that city shard & - & 2,136 / 2,136 & 1,835 / 1,835 & 3,971 / 3,971 \\
Named city absent $\rightarrow$ country fallback & - & 14,338 / 14,345 & - & 14,338 / 14,345 \\
\midrule
\multicolumn{5}{@{}l}{\textit{Queries without positives, by cause}} \\
Country has no imagery & 714 & 3,021 & 0 & 3,735 \\
City has no imagery & 0 & 14,345 & 0 & 14,345 \\
Place resolved, no patch of the category & 134 & 321 & 481 & 936 \\
Total & 848 & 17,687 & 481 & 19,016 \\
\bottomrule
\end{tabular}
\caption{\textbf{Routing outcomes for every \oursbench{} query.} ``Named city absent'' means that no corpus patch carries the queried (country, city) pair.}
\label{tab:allqueries}
\end{table}

For these 936 queries, we test whether the similarity of the top result separates them from queries with positives. The area under the ROC curve is 0.51-0.71 across the four vision-language rankers of \cref{tab:shardsize} (0.77-0.92 at the country and city stages, 0.24-0.68 at the specialized stage). We then compute a score that also credits abstention. An abstention on one of the 936 queries counts as correct, and an abstention on an answerable query counts as a miss. Thresholds chosen on a development half raise this score by 0.001-0.019, where a perfect rule would raise it by 0.173. Abstention in \ours{} is therefore defined on place alone.

\subsection{Scene-Disjoint Gallery}
\label{app:scenedisjoint}

To test whether the fine-tuning gains depend on having seen the gallery during training, we limit the gallery to patches whose source scene contributes no patch to the training split. This leaves 23,117 patches from 1,606 scenes, which we call the scene-disjoint gallery. Relevance is restricted to the same patches, and we score the queries that keep at least one positive. Most of these patches belong to the validation split, which was used only to compute the validation loss during training.

\begin{table}[h]
\centering
\small
\setlength{\tabcolsep}{5pt}
\begin{tabular}{@{}lccccc@{}}
\toprule
\textbf{Ranker within shard} & \textbf{Overall} & \textbf{Country} & \textbf{City} & \textbf{Specialized} & \textbf{$\Delta$ vs.\ pretrained} \\
\midrule
Random order & 0.429 & 0.410 & 0.513 & 0.251 & - \\
POI/category lexical match & 0.734 & 0.835 & 0.798 & 0.268 & - \\
SigLIP-L/16 & 0.582 & 0.628 & 0.651 & 0.264 & - \\
SigLIP2-L/16 & 0.625 & 0.672 & 0.696 & 0.293 & - \\
\hl SigLIP2-(Ours) & 0.650 & 0.705 & 0.717 & 0.308 & \textbf{+0.025} [0.019, 0.032] \\
\bottomrule
\end{tabular}
\caption{\textbf{\oursbench{} on a scene-disjoint gallery} (nDCG@10, country+city routing, 2,022 queries). The gallery contains only patches from scenes with no patch in the training split. Metadata-only rows are means over ten random tie-breaking orders. $\Delta$: change from fine-tuning with a 95\% paired bootstrap interval over queries.}
\label{tab:scenedisjoint}
\end{table}

The fine-tuning gain of SigLIP2 in \cref{tab:geo_deltas} is reproduced on the scene-disjoint gallery (\cref{tab:scenedisjoint}), where it is larger than on the full corpus ($+0.025$ against $+0.015$). As on the full corpus, SigLIP2-(Ours) is the best vision-language ranker (0.650), and the metadata-only lexical ranker (0.73) scores above all vision-language rankers, which is expected because relevance is defined from the same metadata fields that it matches. Absolute values are higher than in \cref{tab:geo} because the shards are smaller (median 49 candidates against 284), which also raises the random-order reference to 0.43. Under global search, every model stays below 0.007 on this gallery. The scene-disjoint subset removes scene-level overlap with training while keeping the same cities and countries and the same metadata-derived relevance.

\subsection{Specialized Stage with the Fine-Grained Label in the Query}
\label{app:specexplicit}

At the specialized stage, the query text states a generic category while relevance follows a fine-grained label (\cref{supp:benchmark}). \Cref{tab:spec_explicit} repeats this stage with the fine-grained label used as the query text, with identical routing and relevance.

\begin{table}[h]
\centering
\small
\setlength{\tabcolsep}{6pt}
\begin{tabular}{@{}lcc@{}}
\toprule
\textbf{Ranker} & \textbf{Generic category (\cref{tab:geo_routing})} & \textbf{Fine-grained label in query} \\
\midrule
RemoteCLIP ViT-L/14 & 0.078 & 0.177 \\
SigLIP-L/16 & 0.084 & 0.186 \\
SigLIP2-L/16 & 0.096 & 0.211 \\
\hl SigLIP2-(Ours) & \textbf{0.102} & \textbf{0.230} \\
\bottomrule
\end{tabular}
\caption{\textbf{Specialized stage} (1,358 queries with positives, nDCG@10, country+city routing) with the generic category or the underlying fine-grained label as the text given to the ranker.}
\label{tab:spec_explicit}
\end{table}

Stating the fine-grained label in the query more than doubles nDCG@10 for every model. With explicit labels, fine-tuning helps SigLIP2 ($+0.020$ $[0.013, 0.026]$; 95\% paired bootstrap interval). The specialized-stage numbers in \cref{tab:geo_routing} thus reflect that the query text does not state the fine-grained label.

\subsection{Attribute Queries inside a Place}
\label{app:attr}

The released captions list visible attributes after the category. This allows queries with three parts: a category, an attribute, and a place (\eg, ``\textit{Residential with swimming pool in Brasilia, Brazil}''). We build such queries from the attribute phrases of the captions on the scene-disjoint gallery of \cref{app:scenedisjoint}, at the country and city stages. A patch is relevant when it lies in the named place, carries the named category in its metadata, and has the attribute phrase in its caption. A query is kept when the patches of its place and category include at least one relevant and at least three non-relevant patches, and we keep at most ten queries per place shard. The queries are split into a development half and a test half. The development half is used only to choose the text given to the ranker and to fit the calibration of \cref{app:prob}, and all numbers are reported on the test half. The test half has 2,465 queries over 583 attribute phrases.

Inside the place shard, we compare three methods. The first ranks the whole shard with the vision-language model. The second is the metadata category lookup, which returns the patches of the named category first, in random order, and is reported as an expected value. The third is the three-level cascade, in which the patches of the named category are ordered by the vision-language model on the attribute text. The text given to the ranker is chosen per method. Inside the cascade, it is the attribute phrase alone for all three rankers. Over the whole shard, it is the attribute phrase alone for the pretrained rankers and ``a satellite image of \{category\} with \{attribute\}'' for the fine-tuned one.

\begin{table}[h]
\centering
\small
\setlength{\tabcolsep}{5pt}
\begin{tabular}{@{}lccc@{}}
\toprule
\textbf{Ranker} & \textbf{VLM over place shard} & \textbf{Cascade} & \textbf{Cascade $-$ lookup [95\% interval]} \\
\midrule
SigLIP-L/16 & 0.398 & 0.601 & $+0.176$ $[0.164, 0.188]$ \\
SigLIP2-L/16 & 0.419 & 0.622 & $+0.197$ $[0.185, 0.209]$ \\
\hl SigLIP2-(Ours) & 0.471 & 0.658 & $+0.233$ $[0.220, 0.245]$ \\
\bottomrule
\end{tabular}
\caption{\textbf{Attribute queries inside a place.} Each entry is nDCG@10 on the test half of the queries on the scene-disjoint gallery (2,465 queries), with the country and city stages pooled. \emph{VLM over place shard}: the metadata filter is applied, and the vision-language model then ranks all patches of the place. \emph{Cascade}: the metadata filter and the metadata category lookup are applied, and the vision-language model then orders the patches of the category by the attribute text. \emph{Category lookup}: patches of the named category are placed first, in random order (expected value, 0.425). The last column gives the gain of the cascade over the category lookup, with intervals from a paired bootstrap over place shards.}
\label{tab:attr}
\end{table}

The cascade achieves 0.601-0.658 nDCG@10, compared with 0.425 for the category lookup and 0.398-0.471 for the vision-language model over the shard (\cref{tab:attr}). Its gain over the lookup, $+0.176$ to $+0.233$, measures how well the vision-language model orders patches that share place and category. As a control, we replace the attribute in the query by a different attribute of the same category. The cascade then returns to the level of the lookup for every ranker (differences between $-0.005$ and $+0.001$, all intervals containing zero). Inside the cascade, fine-tuned minus pretrained is $+0.036$ $[0.028, 0.044]$ for SigLIP2 (paired bootstrap over place shards).

\subsection{Shard Size and Country Coverage}
\label{app:shardsize}

\begin{table}[h]
\centering
\small
\setlength{\tabcolsep}{4.5pt}
\begin{tabular}{@{}lccccc@{\hspace{12pt}}cc@{}}
\toprule
 & \multicolumn{5}{c}{\textbf{Candidates in the routed shard}} & \multicolumn{2}{c}{\textbf{Query country}} \\
\cmidrule(lr){2-6}\cmidrule(l){7-8}
\textbf{Ranker} & \textbf{1-10} & \textbf{11-100} & \textbf{101-1k} & \textbf{1k-10k} & \textbf{$>$10k} & \textbf{Top-10} & \textbf{Other 124} \\
\midrule
Queries & 313 & 1,002 & 2,056 & 930 & 153 & 1,304 & 3,150 \\
\midrule
Random order (expected) & 0.762 & 0.335 & 0.206 & 0.235 & 0.266 & 0.184 & 0.323 \\
RemoteCLIP ViT-L/14 & 0.791 & 0.443 & 0.357 & 0.505 & 0.678 & 0.302 & 0.509 \\
SigLIP-L/16 & 0.808 & 0.446 & 0.362 & 0.519 & 0.713 & 0.317 & 0.515 \\
SigLIP2-L/16 & \textbf{0.829} & 0.492 & 0.401 & 0.569 & 0.746 & 0.346 & 0.561 \\
\hl SigLIP2-(Ours) & 0.828 & \textbf{0.504} & \textbf{0.420} & \textbf{0.585} & \textbf{0.747} & \textbf{0.353} & \textbf{0.580} \\
\bottomrule
\end{tabular}
\caption{\textbf{nDCG@10 by shard size and by country coverage} (country+city routing, 4,454 queries with positives). ``Top-10'' are the ten countries with the most patches (60.5\% of the corpus). The random-order row is the expected value given each query's shard size and number of relevant patches.}
\label{tab:shardsize}
\end{table}

\Cref{tab:shardsize} shows that the benchmark score depends strongly on the size of the selected shard (the number of candidate patches that remain after the metadata filter). In shards of at most ten patches, random order already reaches 0.76 and the best model achieves 0.83. The margin of the vision-language rankers over random order then grows with shard size, from 0.11-0.17 in shards of 11 to 100 patches to 0.41-0.48 in shards above 10,000 patches. The ten most frequent countries score lower than the other 124 countries with scored queries (0.35 against 0.58 nDCG@10 for SigLIP2-(Ours)) because their shards are larger while relevance stays category-level. The model order is the same in every shard-size bin above ten patches. The overall average mixes queries in very small shards with queries in larger shards, where the rankers differ most from random order.

\paragraph{Country robustness.} The model order of \cref{tab:geo} is unchanged when the scores are averaged over countries. Over the 127 countries with at least five queries with positives, nDCG@10 is 0.601 for SigLIP2-(Ours), against 0.528-0.580 for the other rankers.

\subsection{Uncertainty of the External Results}
\label{app:uncertainty}

This subsection gives the sampling uncertainty of the external classification and retrieval results. For zero-shot classification (\cref{tab:cls}), the binomial 95\% interval on a single accuracy is at most $\pm2.2$\,pp (AID, 2,000 images) and below $\pm1.0$\,pp for the five benchmarks with at least 10,000 images. For the change from fine-tuning, we treat the fine-tuned and the pretrained model of each pair as independent, which is conservative for a paired comparison. The 95\% interval on the seven-benchmark mean change is then $+3.49\pm0.59$\,pp for SigLIP2 and $+2.98\pm0.63$\,pp for CLIP. The per-benchmark changes are distinguishable from zero except on AID for both models and on EuroSAT for CLIP.

For RSICD and RSITMD (\cref{tab:retrieval}), we use a paired bootstrap. We resample test images (for image-to-text) and captions (for text-to-image) with replacement 5,000 times, and keep the pairing between the fine-tuned and the pretrained model. The resulting intervals on the change in overall mean recall are given in \cref{ssec:exp_ret}. Text-to-image recall, averaged over the two datasets, improves by $+5.77$\,pp $[5.10, 6.46]$ for CLIP and $+3.55$\,pp $[2.88, 4.22]$ for SigLIP2. Image-to-text recall changes by $+2.43$\,pp $[0.92, 3.91]$ for CLIP and $+1.31$\,pp $[-0.18, 2.83]$ for SigLIP2. The overall changes are thus distinguishable from test-set noise. They come mainly from the text-to-image direction, which is the direction of the place-constrained retrieval studied in \cref{ssec:exp_geo}.

\paragraph{Sensitivity to the classification prompt.} All classification results use the single prompt ``a satellite image of \{class\}''. We repeat the evaluation of the pretrained SigLIP and of the pretrained and the fine-tuned SigLIP2 with four alternatives: ``a satellite photo of \{class\}.'', ``an aerial image of \{class\}.'', ``This is a photo of \{class\}.'', and the mean text embedding of eight remote-sensing templates. Under the four alternatives, fine-tuning changes the seven-benchmark mean in the same direction as under the single prompt, by $+3.3$ to $+4.2$\,pp for SigLIP2. SigLIP2-(Ours) has the highest mean of the three models under every prompt.

\subsection{Place Recognition on the Scene-Disjoint Gallery}
\label{app:geoprobe}

We test whether our fine-tuned models recognise where a patch lies. The test uses the scene-disjoint gallery of \cref{app:scenedisjoint}, whose patches come from scenes with no patch in the training split. Each patch is classified zero-shot among the 140 corpus countries with the prompt ``a satellite image in \{country\}.'' and among the 2,460 country-city pairs with ``a satellite image in \{city\}, \{country\}.'' The prompts are lower-cased for SigLIP2 (\cref{app:padding}). We also fit a linear classifier for the country (a linear probe) on the frozen image embeddings of 120,000 patches outside the scene-disjoint gallery and apply it to the scene-disjoint patches. The effect of the place names alone is measured on identical images in \cref{app:ablation}.

\begin{table}[h]
\centering
\small
\setlength{\tabcolsep}{5pt}
\begin{tabular}{@{}lccccc@{}}
\toprule
 & \multicolumn{2}{c}{\textbf{Country, zero-shot}} & \multicolumn{2}{c}{\textbf{City, zero-shot}} & \textbf{Country,} \\
\cmidrule(lr){2-3}\cmidrule(lr){4-5}
\textbf{Model} & \textbf{Top-1} & \textbf{Top-5} & \textbf{Top-1} & \textbf{Top-5} & \textbf{linear probe} \\
\midrule
CLIP ViT-L/14 & 26.18 & 53.29 & 2.20 & 9.23 & 82.78 \\
\hl CLIP-(Ours) & \textbf{55.39} & 83.10 & \textbf{11.15} & \textbf{31.29} & 86.35 \\
\midrule
RemoteCLIP ViT-L/14 & 4.81 & 17.80 & 0.57 & 2.86 & 79.76 \\
\midrule
SigLIP-L/16 & 20.81 & 38.33 & 1.08 & 4.22 & 80.40 \\
SigLIP2-L/16 & 23.94 & 50.18 & 1.44 & 6.47 & 84.04 \\
\hl SigLIP2-(Ours) & 53.36 & \textbf{83.43} & 8.65 & 25.37 & \textbf{88.85} \\
\bottomrule
\end{tabular}
\caption{\textbf{Place recognition on the scene-disjoint gallery} (accuracy in \%). All rows use the 23,117 patches from scenes with no patch in the training split. Always predicting the most frequent country gives 20.3\%.}
\label{tab:geoprobe}
\end{table}

Both fine-tuned models name the country of a scene-disjoint patch more often than their pretrained counterparts (\cref{tab:geoprobe}). Country top-1 accuracy changes by $+29.2$\,pp $[28.6, 29.9]$ for CLIP and $+29.4$\,pp $[28.8, 30.1]$ for SigLIP2 (paired bootstrap over patches). Top-1 accuracy over the 2,460 country-city pairs changes by $+9.0$\,pp $[8.5, 9.4]$ for CLIP and $+7.2$\,pp $[6.9, 7.6]$ for SigLIP2. The linear probe agrees, with country accuracy increasing for CLIP ($+3.6$\,pp $[3.2, 4.0]$) and for SigLIP2 ($+4.8$\,pp $[4.4, 5.2]$). Class-balanced zero-shot country top-1 accuracy follows the same pattern. It rises from 15.8\% to 30.9\% for CLIP and from 14.4\% to 33.5\% for SigLIP2.

We also compare with the six EO-specific baselines of \cref{tab:cls} that our code evaluates, on the same gallery. None of them approaches our fine-tuned models: their zero-shot country top-1 accuracy is 4.8-29.0\%, and their top-1 accuracy over the country-city pairs is at most 4.3\%.

\paragraph{Proximity of the scene-disjoint patches to training patches.}
\label{app:spatial}
The scene-disjoint patches share no source scene with the training split, but adjacent scenes can cover neighbouring or overlapping ground. We therefore measure how close each scene-disjoint patch lies to the training patches. For every patch of the scene-disjoint gallery (23,117 patches, 1,606 scenes), we compute two quantities: the distance between its footprint centre and the nearest of the 419,554 \oursdata{} training patches, and the largest fraction of its footprint covered by one of them. The median distance is 0.18\,km, and a patch is about 0.14\,km wide. Of the gallery patches, 47.2\% overlap a training patch, and 20.6\% overlap one by more than half. Further, 97.0\% lie within 1\,km of a training patch, and for 97.9\% the nearest training patch is in the same city. In total, 46 patches from 21 scenes lie beyond 5\,km. \Cref{tab:spatial} repeats the zero-shot country test of \cref{tab:geoprobe} within these strata.

\begin{table}[h]
\centering
\small
\setlength{\tabcolsep}{4pt}
\begin{tabular}{@{}lrcccc@{}}
\toprule
 & & \textbf{SigLIP} & \multicolumn{2}{c}{\textbf{SigLIP2}} & \textbf{Fine-tuned $-$ pretrained (pp)} \\
\cmidrule(lr){3-3}\cmidrule(lr){4-5}\cmidrule(l){6-6}
\textbf{Patches} & \textbf{$n$} & \textbf{Pre.} & \textbf{Pre.} & \textbf{Ours} & \textbf{SigLIP2} \\
\midrule
All & 23,117 & 20.8 & 23.9 & 53.4 & $+29.4$ $[27.1, 31.9]$ \\
No overlap with a training patch & 12,202 & 20.7 & 22.5 & 50.7 & $+28.2$ $[25.9, 30.5]$ \\
Overlap $>0$ & 10,915 & 21.0 & 25.5 & 56.3 & $+30.8$ $[27.7, 33.8]$ \\
Overlap $>50\%$ & 4,755 & 20.0 & 28.8 & 59.8 & $+31.0$ $[27.0, 35.0]$ \\
\midrule
0-0.2\,km from a training patch & 12,425 & 21.4 & 25.1 & 55.8 & $+30.8$ $[27.9, 33.7]$ \\
0.2-1\,km & 9,991 & 20.7 & 23.4 & 51.5 & $+28.2$ $[25.9, 30.6]$ \\
1-5\,km & 655 & 12.8 & 12.2 & 35.7 & $+23.5$ $[18.5, 28.6]$ \\
$>5$\,km & 46 & 6.5 & 6.5 & 30.4 & $+23.9$ $[2.9, 40.6]$ \\
\bottomrule
\end{tabular}
\caption{\textbf{Zero-shot country top-1 accuracy (\%) by proximity to the training patches}. Intervals are 95\% bootstrap intervals over source scenes, which are wider than the patch-level intervals of \cref{app:geoprobe}. Distances are measured to the \oursdata{} training patches.}
\label{tab:spatial}
\end{table}

The gain of SigLIP2-(Ours) is similar for patches that overlap a training patch and for patches that do not, so it does not stem from pixels seen in training. The gain is largest close to training imagery and remains positive as the distance grows (\cref{tab:spatial}).

\paragraph{Place queries without the metadata filter.} We next test place knowledge in the retrieval direction. All patches of the scene-disjoint gallery are ranked against a query that names a place, and no metadata filter is applied. We use three types of query. Country queries, ``a satellite image in \{country\}.'', cover the 66 countries with at least 20 patches in the gallery. City queries, ``a satellite image in \{city\}, \{country\}.'', cover the 281 country-city pairs with at least 20 patches. Category-country queries, ``a satellite image of \{category\} in \{country\}.'', cover the 358 category-country combinations with at least five patches. A patch is relevant if its metadata matches the place or, for the third type, the place and the category.

\begin{table}[h]
\centering
\small
\setlength{\tabcolsep}{5pt}
\begin{tabular}{@{}lcccc@{}}
\toprule
 & \textbf{Country} & \textbf{City} & \multicolumn{2}{c}{\textbf{Category + country}} \\
\cmidrule(lr){4-5}
\textbf{Model} & \textbf{P@10} & \textbf{P@10} & \textbf{nDCG@10} & \textbf{Top-10 in country (\%)} \\
\midrule
Random order & 0.017 & 0.005 & 0.003 & 2.0 \\
\midrule
SigLIP-L/16 & 0.135 & 0.040 & 0.055 & 16.6 \\
SigLIP2-L/16 & 0.311 & 0.087 & 0.096 & 26.1 \\
\hl SigLIP2-(Ours) & \textbf{0.462} & \textbf{0.218} & \textbf{0.239} & \textbf{54.8} \\
\bottomrule
\end{tabular}
\caption{\textbf{Place queries ranked over the whole scene-disjoint gallery, without the metadata filter.} Macro-averages over queries. ``Top-10 in country'' is the share of the ten highest-ranked patches that lie in the named country.}
\label{tab:t2place}
\end{table}

\Cref{tab:t2place} agrees with the zero-shot place classification of \cref{tab:geoprobe}. Over its pretrained counterpart, SigLIP2-(Ours) raises country P@10 by $+0.152$ $[0.071, 0.229]$, city P@10 by $+0.131$ $[0.101, 0.162]$, and nDCG@10 on category-country queries by $+0.143$ $[0.123, 0.162]$ (paired bootstrap over queries). When the country filter is applied to the same category-country queries, SigLIP2-(Ours) achieves 0.404 nDCG@10, compared with 0.239 without the filter.

\subsection{Learned Geographic Router}
\label{app:router}

\paragraph{Setup.} The learned router of \cref{ssec:vectordb} predicts the country and city of a patch from its stored image embedding, so that patches without place labels can still be matched to the place named in a query. We evaluate it on the scene-disjoint gallery of \cref{app:scenedisjoint}, with the 2,022 benchmark queries that have a relevant patch there. The queries are split into a development half and a test half by a hash of the query identifier, which gives 1,041 test queries. All weights are chosen on the development half, and \cref{tab:router} reports the test half.

The two classifiers of the router are multinomial logistic regressions on the L2-normalised image embeddings of the corpus patches outside the gallery scenes. About 398,000 of these patches are used for training and 44,000, from a tenth of the scenes, for choosing the weight decay and the epoch. The city classifier has one class per country-city pair with at least 50 such patches (1,083 classes) and covers 94\% of the gallery patches. The standard deviation of the scores over three repeated trainings is at most 0.002. The chosen weight $\lambda_c$ of the country term is 0.03 or 0.05 for every model. For SigLIP2-(Ours), the test score changes by less than 0.01 when $\lambda_c$ varies between 0.02 and 0.1. \Cref{tab:router} also has two comparison columns that use neither place labels nor the router. One ranks the whole gallery with the category text. The other ranks it with the full query text, written as ``\{category\} in \{place\}'' or ``a satellite image of \{category\} in \{place\}.'', whichever is better on the development half.

\paragraph{Accuracy and controls.} On the gallery, the country classifier reaches 83.0-90.2\% top-1 accuracy across the three models (96-98\% top-5), with SigLIP2-(Ours) highest, and 59.2-71.0\% when accuracy is averaged over countries. The city classifier achieves 67.8-74.2\% top-1 accuracy on patches of covered cities. As controls, a router trained on permuted labels and a router asked for a wrong country both score at or below the level of ranking the whole gallery with the category text (0.000-0.006). Keeping only the patches of the single most likely country, as a hard filter, is weaker than the score of \cref{eq:router} at country level (0.229-0.306 against 0.277-0.351 nDCG@10). Routing by zero-shot place prompts instead of a trained classifier is also weaker: the best prompt-based variant obtains 0.036-0.075 for the two pretrained models and 0.166 for SigLIP2-(Ours).

Fine-tuning improves the scores obtained with the router for SigLIP2 by $+0.028$ nDCG@10 at country level, and by $+0.043$ with the city classifier, with paired intervals excluding zero.

\begin{table}[h]
\centering
\small
\setlength{\tabcolsep}{5pt}
\begin{tabular}{@{}llccccc@{}}
\toprule
 & & \multicolumn{5}{c}{\textbf{Share of gallery scenes without place labels}} \\
\cmidrule(l){3-7}
\textbf{Ranker and level} & \textbf{Method} & \textbf{0} & \textbf{0.25} & \textbf{0.5} & \textbf{0.75} & \textbf{1} \\
\midrule
\hl SigLIP2-(Ours), country & Filter only & 0.437 & 0.389 & 0.312 & 0.208 & 0.000 \\
 & Filter + all unlabelled & 0.437 & 0.015 & 0.010 & 0.007 & 0.005 \\
 & Filter + router & 0.437 & \textbf{0.419} & \textbf{0.400} & \textbf{0.374} & \textbf{0.351} \\
\hl SigLIP2-(Ours), country+city & Filter only & 0.660 & 0.563 & 0.431 & 0.273 & 0.000 \\
 & Filter + all unlabelled & 0.660 & 0.015 & 0.010 & 0.007 & 0.005 \\
 & Filter + router & 0.660 & \textbf{0.606} & \textbf{0.562} & \textbf{0.520} & \textbf{0.475} \\
\midrule
SigLIP2-L/16, country+city & Filter only & 0.636 & 0.543 & 0.419 & 0.264 & 0.000 \\
 & Filter + router & 0.636 & \textbf{0.580} & \textbf{0.532} & \textbf{0.485} & \textbf{0.432} \\
\bottomrule
\end{tabular}
\caption{\textbf{Galleries with partial place labels} (nDCG@10, test half, mean of three random draws of unlabelled scenes; the standard deviation over draws is at most 0.018). \emph{Filter only}: unlabelled patches cannot be retrieved. \emph{Filter + all unlabelled}: every unlabelled patch joins the candidate set. \emph{Filter + router}: labelled patches are filtered by metadata and unlabelled patches are scored with \cref{eq:router}. At share 1, this row equals the router columns of \cref{tab:router}.}
\label{tab:router_partial}
\end{table}
\input{arxiv/figures/fig_router_partial}

\paragraph{Partial labels.} \Cref{tab:router_partial} and \cref{fig:router_partial} test galleries in which only some patches carry place labels, by removing the place labels of a random share of the gallery scenes. The labelled patches are then filtered by metadata, and the unlabelled patches are scored by the router. At every share above zero, this combination scores higher than the filter alone and than adding every unlabelled patch to the candidate set. This holds for all three rankers (the table shows two of them) and for every draw.

\paragraph{Role of nearby training imagery.} The router is a tool for unlabelled imagery of regions that the labelled archive covers (\cref{ssec:exp_geo}), and its gain does not rely on shared pixels. The router's training patches share no source scene with the gallery, but many of them lie close to it: 44\% of the gallery patches overlap a router-training patch, and about 96\% lie within 1\,km of one. A nearest-neighbour lookup among the training patches in embedding space gives 88.7\% country accuracy for SigLIP2-(Ours), against 90.2\% for the linear classifier.

We measure the role of this proximity by training the router without the training patches near the gallery. The measure is the share of the country-filter gain that the router recovers, where the country-filter gain is the gain of the country filter over ranking the whole gallery with the category text. With all training patches, this share is 70-80\%. Removing all training patches within 0.2\,km of a gallery patch, after which no gallery patch shares more than 0.4\% of its area with a training patch, leaves the router with 68.0-77.2\%, and removing those within 1\,km leaves 64-75\%. Removing those within 5\,km and 25\,km leaves 35-45\% and 16-28\%. For comparison, we draw training sets of the same size and country composition as these two sets, but without the distance exclusion. They give 52-64\% and 39-53\%. About half of the decrease thus comes from proximity and the rest from the smaller training set.

\begin{table}[h]
\centering
\small
\setlength{\tabcolsep}{5pt}
\begin{tabular}{@{}lcc@{}}
\toprule
\textbf{Router training patches} & \textbf{Linear router} & \textbf{Nearest-neighbour router} \\
\midrule
All & 70.0-80.0 & 64.1-76.5 \\
None within 5\,km of a gallery patch & 34.5-45.4 & 23.8-38.6 \\
None within 25\,km & 16.2-27.8 & 9.6-22.2 \\
None within 100\,km & 10.2-18.1 & 6.5-14.8 \\
\midrule
City withheld & 38.5-51.6 & 25.8-41.9 \\
1-degree cell withheld & 35.5-48.8 & 23.5-43.8 \\
Country withheld & 0.6-1.9 & 0.0 \\
\midrule
Zero-shot country prompt (no router training) & \multicolumn{2}{c}{7.2-29.9} \\
\bottomrule
\end{tabular}
\caption{\textbf{Nearest-neighbour router and withheld regions.} Each entry is the share (\%) of the gain of the country filter over ranking the whole gallery with the category text that is recovered at country level. Values are ranges over the three rankers on the test half of the queries. The distance rows remove every training patch within the stated distance of any gallery patch. The city and cell rows withhold a fifth of the cities (489 of 2,460) or of the 1-degree latitude-longitude cells of each country (235 of 1,190). They use the country queries restricted to the gallery patches of the withheld units. The country row withholds every country once, in five groups. \emph{Zero-shot country prompt}: the similarity to ``a satellite image in \{country\}.'' is added to the score in place of the router term.}
\label{tab:router_withheld}
\end{table}

\paragraph{Nearest-neighbour router and withheld regions.} \Cref{tab:router_withheld} compares the linear router with a training-free nearest-neighbour router. The nearest-neighbour router replaces the classifier posteriors in \cref{eq:router} by a similarity-weighted vote of the nearest router-training patches in embedding space. Its number of neighbours, its vote temperature, and $\lambda_c$ are chosen on the development half. With all training patches, the linear router is 0.015-0.031 nDCG@10 higher at country level and 0.026-0.041 higher with the city classifier. The 95\% paired bootstrap intervals over queries exclude zero for all three rankers. The linear router also needs less memory and time. Its two classifiers take about 5\,MB, against 1.6\,GB for the stored training embeddings (about 325 times less), and they assign a place to a patch about 200 times faster with exact search on a CPU. Finally, the linear router stays higher at every exclusion distance, by 0.029-0.053 at 5\,km, where no ground is shared with the gallery.

We also withhold whole regions from router training. With a fifth of the cities or of the 1-degree cells of each country withheld, the linear router recovers 38.5-51.6\% and 35.5-48.8\% of the country-filter gain (\cref{tab:router_withheld}). When a whole country is withheld, the routers have no labelled patch of it, and the score with the router stays at the level of ranking the whole gallery with the category text. In this case, the similarity to the prompt ``a satellite image in \{country\}.'' can be added to the score, which involves no router training. This addition recovers 7.2-29.9\% of the country-filter gain, the most for SigLIP2-(Ours). Normalising these similarities with a softmax over the 140 country prompts, with the temperature and the weight chosen on the development queries, raises this share to 14.3-39.7\% (39.7\% for SigLIP2-(Ours)). The text prompt therefore covers a country without router-training patches, and the learned router serves the others.

\subsection{The Pipeline as One Probabilistic Scorer}
\label{app:prob}

\paragraph{Factors.} \Cref{eq:prob} scores a patch by the log-probability of three events: the patch lies in the queried place $\ell_q=(c_q,m_q)$, it shows the queried category $k_q$, and it shows the queried attribute $a_q$. The three events are taken as conditionally independent given the evidence stored for the patch, which gives one factor per event. The place factor is the indicator $\mathbf{1}[g_x=\ell_q]$ when the place label $g_x$ is stored. Otherwise it is the posterior of the router of \cref{eq:router}, used as trained: $p(c_q\mid\mathbf{v}_x)$ for a country query and $p(m_q\mid\mathbf{v}_x)$ for a city query, whose classes are country-city pairs. For a city outside the classifier's classes, it is $p(c_q\mid\mathbf{v}_x)$ times the posterior of its remaining class. The category factor combines the image embedding with the category record by the naive-Bayes rule, with the two taken as conditionally independent given the category,
\begin{equation}
P\big(k_q\mid r_x,\mathbf{v}_x\big)=\sigma\big(\alpha\cos(\mathbf{t}_q,\mathbf{v}_x)+\beta+\rho(r_x,k_q)\big),
\label{eq:prob_cat}
\end{equation}
where $\sigma$ is the logistic function, $\mathbf{t}_q$ is the embedding of the category text as in \cref{eq:router}, and $\rho$ is the log-likelihood ratio of the record. It equals $\rho_1$ when $r_x=k_q$, $\rho_0$ when a different category is stored, and $0$ when no record is stored or $k_q$ is not a category of the records. The attribute factor is $\sigma(\alpha_a\cos(\mathbf{t}^{a}_q,\mathbf{v}_x)+\beta_a)$, where $\mathbf{t}^{a}_q$ is the embedding of the attribute phrase. It is omitted when the query states no attribute.

\paragraph{Calibration.} All parameters are fitted by likelihood on the development half of the queries (\cref{app:router,app:attr}), over the patches of the queried place, and none is chosen on a retrieval metric. The pair $(\alpha,\beta)$ is fitted by logistic regression of relevance on the cosine (Platt scaling). The ratios $\rho_1$ and $\rho_0$ are computed from the counts of matching and non-matching records among relevant and non-relevant patches. The pair $(\alpha_a,\beta_a)$ is fitted by logistic regression of the presence of the attribute phrase in the caption on the cosine with the attribute text. For the attribute queries, whose relevance requires the stored category, the category target is the record itself. On the test half, the expected calibration error (20 equal-width bins) of the fitted factors and of the router posterior is at most 0.053 across the three rankers.

\paragraph{Special cases.} The pipeline of \cref{ssec:vectordb} and the cascade of \cref{app:attr} are two special cases of \cref{eq:prob}. First, with every place label stored and the category factor computed from the embedding alone ($\rho\equiv 0$), \cref{eq:prob} is the metadata filter followed by the cosine ranking, because $\log$ and $\sigma$ are monotone. It then returns the same top-10 lists as the pipeline of \cref{ssec:vectordb} for all test queries of \cref{app:router} and all three rankers. Second, with the record taken as certain ($\rho_1\to\infty$, $\rho_0\to-\infty$), it returns the same top-10 lists as the three-level cascade of \cref{app:attr} for all test attribute queries.

\begin{table}[h]
\centering
\small
\setlength{\tabcolsep}{4pt}
\begin{adjustbox}{max width=\linewidth}
\begin{tabular}{@{}lccccccc@{}}
\toprule
 & & \multicolumn{2}{c}{\textbf{Half unlabelled}} & \multicolumn{2}{c}{\textbf{All unlabelled}} & \multicolumn{2}{c}{\textbf{Area difference [95\% interval], scorer minus}} \\
\cmidrule(lr){3-4}\cmidrule(lr){5-6}\cmidrule(l){7-8}
\textbf{Ranker} & \textbf{All labels} & \textbf{Hard route} & \textbf{Scorer} & \textbf{Hard route} & \textbf{Scorer} & \textbf{hard route} & \textbf{tuned sum} \\
\midrule
SigLIP-L/16 & 0.754 & 0.575 & 0.638 & 0.419 & 0.504 & $+0.057$ $[0.051, 0.063]$ & $+0.001$ $[-0.001, 0.004]$ \\
SigLIP2-L/16 & 0.768 & 0.603 & 0.665 & 0.470 & 0.550 & $+0.053$ $[0.047, 0.059]$ & $+0.004$ $[0.002, 0.007]$ \\
\hl SigLIP2-(Ours) & 0.782 & 0.635 & 0.690 & 0.511 & 0.588 & $+0.050$ $[0.043, 0.056]$ & $+0.005$ $[0.003, 0.008]$ \\
\bottomrule
\end{tabular}
\end{adjustbox}
\caption{\textbf{Hidden place labels: unified scorer against a hard route.} Each entry is nDCG@10 on the test half of the benchmark queries (1,041 queries), on the scene-disjoint gallery. Place labels are removed for a random share of the gallery scenes, while category records stay stored for every patch. Scores are the mean of three draws, and of one draw when all scenes are unlabelled. \emph{Hard route}: each unlabelled patch is assigned to its most likely place under the router, and then the metadata filter, the category lookup, and the vision-language ordering are applied. \emph{Scorer}: \cref{eq:prob} with the calibration of \cref{app:prob}. \emph{Area difference}: the difference in area under the nDCG@10 curve as the unlabelled share goes from 0 to 1, with paired bootstrap intervals over queries. \emph{Tuned sum}: the score sum whose weights are chosen for nDCG@10 on the development half.}
\label{tab:prob}
\end{table}

\paragraph{Hidden place labels.} \Cref{tab:prob} removes the place labels of a random share of the gallery scenes, as in \cref{tab:router_partial}. It compares the scorer of \cref{eq:prob} with a hard route, which assigns each unlabelled patch to its most likely place under the router and then applies the metadata filter, the category lookup, and the vision-language ordering. With all labels stored, both give 0.754-0.782 nDCG@10 on the benchmark queries. This is above the 0.594-0.660 of the country+city filter of \cref{tab:router} because the category record is used. We summarise each method by the area under its nDCG@10 curve over the unlabelled share. In this area, the scorer is 0.050-0.057 higher than the hard route on the benchmark queries and 0.041-0.047 higher on the attribute queries of \cref{app:attr}. The 95\% paired bootstrap intervals over queries exclude zero for all three rankers at every share above zero.

On the benchmark queries, we also compare the scorer with a tuned score sum, $\cos(\mathbf{t}_q,\mathbf{v}_x)+w_r\mathbf{1}[r_x=k_q]+w_p\log p(\ell_q\mid\mathbf{v}_x)$. Its last term is applied to the unlabelled patches, and $w_r$ and $w_p$ are chosen for nDCG@10 on the development half. The difference in area, scorer minus this sum, is $+0.001$ to $+0.005$ for the three rankers (\cref{tab:prob}). The calibrated factors match the tuned score sum without a weight chosen on a retrieval metric.

\subsection{Controlled Caption Ablation}
\label{app:ablation}

This ablation measures the effect of caption content. We fine-tune SigLIP2-L/16 (512) on the \oursdata{} training images (419,554 patches) with three caption variants on identical images: the category only, the caption with city and country removed, and the full caption (\cref{tab:ablation}). All three variants are derived from the released captions. We call each training run of this comparison an arm. All three arms use three epochs, a learning rate of $10^{-6}$, synchronised gradients (effective batch 1,024, per-GPU contrastive batch 128), the same number of optimiser steps, and no augmentation.

\begin{table}[h]
\centering
\small
\setlength{\tabcolsep}{5pt}
\begin{tabular}{@{}lcccc@{}}
\toprule
 & \textbf{Classification,} & \textbf{RSICD/RSITMD} & \multicolumn{2}{c}{\textbf{Country, scene-disjoint (\%)}} \\
\cmidrule(l){4-5}
\textbf{SigLIP2-L/16 (512)} & \textbf{mean of 7 (\%)} & \textbf{mean recall (\%)} & \textbf{Top-1} & \textbf{Top-5} \\
\midrule
Pretrained & 58.47 & 32.49 & 23.94 & 50.18 \\
Category-only captions & 59.43 & 31.61 & 23.68 & 49.57 \\
Captions without place names & 60.07 & 31.47 & 20.04 & 44.18 \\
Full captions & 60.71 & 32.05 & 25.33 & 52.15 \\
\midrule
\hl SigLIP2-(Ours), full captions, main settings & \textbf{61.96} & \textbf{34.92} & \textbf{53.36} & \textbf{83.43} \\
\bottomrule
\end{tabular}
\caption{\textbf{Controlled caption ablation.} The last two columns repeat the zero-shot country test of \cref{tab:geoprobe}. The last row is SigLIP2-(Ours), the model of the main paper (\cref{tab:cls,tab:retrieval}). It uses a learning rate five times higher, unsynchronised gradients, and the full captions of the same 419,554 \oursdata{} patches, evaluated after three epochs (1,230 optimiser steps).}
\label{tab:ablation}
\end{table}

On the external benchmarks, each added part of the caption raises classification accuracy. Adding the generated attribute phrase to the category raises mean classification accuracy by 0.6\,pp, and adding the place names raises it by a further 0.6\,pp. All three arms are 1.0 to 2.2\,pp above the pretrained model on classification, and their mean recall stays within 1.0\,pp of it ($-0.4$ to $-1.0$\,pp) at this low learning rate. Under the main training settings, the full captions of the same \oursdata{} patches give 61.96\% mean classification accuracy and 34.92\% mean recall (SigLIP2-(Ours), last row of \cref{tab:ablation}).

The same three arms measure the effect of caption content on place recognition. The full-caption arm names the country of a scene-disjoint patch more often than the category-only arm, by $+1.7$\,pp $[0.7, 2.7]$ top-1. It also does so more often than the arm whose captions have the place names removed, by $+5.3$\,pp $[4.2, 6.5]$ (paired bootstrap over source scenes). The difference from the arm without place names is similar for patches that overlap a training patch and for patches that do not ($+5.2$ and $+5.4$\,pp). The full-caption arm is the only one that rises above the pretrained model, by 1.4\,pp $[0.3, 2.6]$, while the two arms without place names stay below it. Under the main settings, SigLIP2-(Ours) reaches 53.4\% top-1 accuracy (last row of \cref{tab:ablation}).

\end{document}